\RequirePackage{fix-cm}
\documentclass[11pt]{article}
\usepackage{preprint}

\newcommand{\PaperTitle}{Applications of world models in autonomous driving}
\newcommand{\RunningTitle}{\PaperTitle}
\newcommand{\ArticleType}{Review}
\newcommand{\AuthorList}{%
  Zhengxian~Chen\textsuperscript{1}, Pengyi~Xiao\textsuperscript{1}, Boqi~Li\textsuperscript{2,*}, Jiwei~Yang\textsuperscript{1}, Lechen~Hu\textsuperscript{2}, Wenfeng~Guo\textsuperscript{3}, Jiapeng~Li\textsuperscript{1},\\
  Qizhang~Wu\textsuperscript{1}, Yikai~Zhang\textsuperscript{1}, Yanbiao~Ma\textsuperscript{4}, Xiaoshuai~Hao\textsuperscript{5}, Xiaoxi~Hu\textsuperscript{1}, Chaosheng~Huang\textsuperscript{1,*}}
\newcommand{\AffiliationList}{%
  \textsuperscript{1}\,School of Vehicle and Mobility, Tsinghua University, Beijing, China.\\
  \textsuperscript{2}\,School of Transportation Science and Engineering, Beihang University, Beijing, China.\\
  \textsuperscript{3}\,College of Automotive and Energy Engineering, Tongji University, Shanghai, China.\\
  \textsuperscript{4}\,Gaoling School of Artificial Intelligence, Renmin University of China, Beijing, China.\\
  \textsuperscript{5}\,Li Auto Inc., Beijing, China.%
}
\newcommand{\AuthorNote}{\textsuperscript{*}Correspondence to Boqi Li (\href{mailto:boqili@buaa.edu.cn}{boqili@buaa.edu.cn}) or Chaosheng Huang (\href{mailto:huangchaosheng@tsinghua.edu.cn}{huangchaosheng@tsinghua.edu.cn}).}
\hypersetup{
  pdftitle={\PaperTitle},
  pdfsubject={\ArticleType},
  pdfauthor={Zhengxian Chen, Pengyi Xiao, Boqi Li, Jiwei Yang, Lechen Hu, Wenfeng Guo, Jiapeng Li, Qizhang Wu, Yikai Zhang, Yanbiao Ma, Xiaoshuai Hao, Xiaoxi Hu, Chaosheng Huang},
  pdflang={en-GB},
  pdfdisplaydoctitle=true,
  bookmarksnumbered=true
}

\newcommand{\AbstractText}{World models for autonomous driving predict how traffic scenes evolve and are increasingly used for data generation, representation learning, simulation and planning. The requirements for these applications vary considerably. A simulated driving sequence may provide useful training data yet offer little insight into how surrounding traffic would respond to an alternative manoeuvre. In this Review, we examine driving world models in terms of their future-state representations, rollout mechanisms and roles in the driving system. The choice between sensor observations, structured scene states and latent states affects which prediction errors are observable and how readily they can be assessed. How these errors accumulate depends in part on the rollout mechanism, whereas their consequences depend on the intended application. We examine the evidence for action-conditioned prediction and recursive rollout, two capabilities that require separate evaluation. Existing benchmarks reveal discrepancies between visual fidelity, trajectory adherence and closed-loop performance. To assess how long predictions remain useful for a particular task, we propose reporting the credible rollout horizon. We also consider how computational constraints and prediction reliability affect the use of world models in real-time driving systems.}

\begin{document}

\makepreprinttitle
\begingroup\setlength{\parindent}{0pt}\begin{nrplainbox}{Key points}
\normalsize\raggedright\hyphenpenalty=10000\begin{itemize}[leftmargin=*,itemsep=8pt,topsep=2pt,parsep=0pt]
\item Driving world models can predict future sensor observations, structured scene states or latent states. The choice of representation affects which errors are observable \mbox{and how they can be measured.}
\keypointrule
\item Following a prescribed ego trajectory and predicting how other road users respond to it are distinct capabilities of a driving world model.\keypointrule
\item A model can predict several future states in one pass. Recursive rollout requires feeding predicted states back into the model without new observations.
\keypointrule
\item Visual fidelity alone cannot establish whether a simulated vehicle follows a prescribed trajectory or whether a planner can complete a route in closed-loop simulation.
\keypointrule
\item We define the credible rollout horizon as the longest tested interval during which all task-specific measures stay within predefined limits. It depends on the \mbox{evaluation protocol and reference data.}\keypointrule
\item Onboard world models share computing resources with perception, planning and control. Testing the full system reveals whether predictions arrive before the control deadline.\keypointrule
\end{itemize}
\end{nrplainbox}\endgroup

\newpage
\section{Introduction}\label{sec:introduction}

Choosing a manoeuvre in traffic requires anticipating how other road users might respond. Conventional autonomous-driving systems address this problem through separate perception, prediction, planning and control modules\cite{paden2016survey}. Some end-to-end models learn to map egocentric observations directly to control commands\cite{bojarski2016end}, whereas planning-oriented approaches such as UniAD jointly optimise perception and prediction for planning\cite{hu2023planning}. A further question is whether these systems can predict how the same traffic scene would evolve under different manoeuvres.

In DriveWAM, a world--action model, predicted video features guide action generation\cite{shi2026drivewam}. Selecting an appropriate moment to brake, however, tells us little about how well a model predicts the response of a following vehicle. This response may be visible in a video, an occupancy grid or a vehicle trajectory, whereas latent predictions may require a separate readout.

Previous reviews have examined driving world models from several perspectives\cite{fu2024interplay,feng2025survey,guan2025initial,chen2025connected,jia2025robust,tu2026role,huang2026future,zeng2026latent,hu2026multiagent}, including video generation, future-state representation and planning (Table~\ref{tab:prior-surveys}c). Classifying models by what they predict helps clarify what information each representation preserves and how predictions can be evaluated. The accuracy required of a prediction and the length of time for which it must remain reliable depend on its intended use.

\begin{figure*}[p]
\centering
% Trim only the white margins on page 1 of the source PDF.
% Keep the original artwork. Relabel the action-conditioned example in the typeset figure.
\begin{tikzpicture}
\node[anchor=south west,inner sep=0,outer sep=0] (overview) at (0,0)
  {\includegraphics[page=1,trim=0 8bp 0 19bp,clip,width=\textwidth]{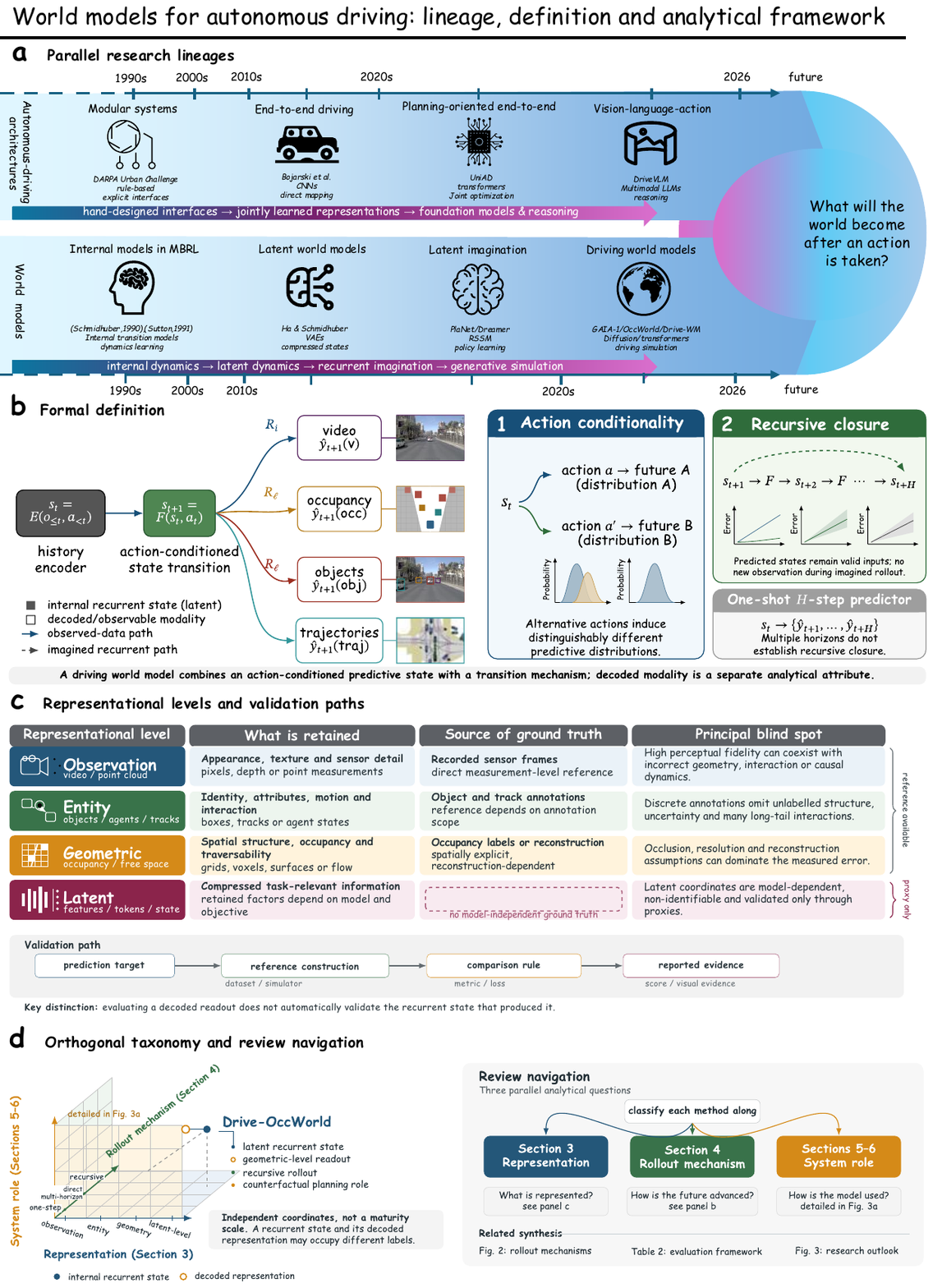}};
\begin{scope}[x={(overview.south east)},y={(overview.north west)},overlay]
\fill[white] (0.041,0.674) rectangle (0.191,0.689);
\node[anchor=west,inner sep=0,font=\sffamily\bfseries\fontsize{8pt}{9pt}\selectfont] at (0.043,0.682)
  {Action-conditioned prediction};
\definecolor{StateBox}{RGB}{85,85,85}
\definecolor{StepBox}{RGB}{79,134,81}
\fill[StateBox] (0.021,0.584) rectangle (0.109,0.618);
\fill[StepBox] (0.157,0.584) rectangle (0.227,0.618);
\node[text=white,align=center,inner sep=0,font=\fontsize{6.35pt}{7.4pt}\selectfont] at (0.065,0.601)
  {$\hat{s}_t=$\\$E(o_{\leq t},a_{<t})$};
\node[text=white,align=center,inner sep=0,font=\fontsize{6.35pt}{7.4pt}\selectfont] at (0.192,0.601)
  {$\hat{s}_{t+1}=$\\$F(\hat{s}_t,a_t)$};
\definecolor{ActionBanner}{RGB}{23,79,120}
\fill[ActionBanner] (0.552,0.6631) rectangle (0.749,0.6816);
\node[inner sep=0,font=\sffamily\bfseries\fontsize{7.6pt}{8pt}\selectfont,text=white] at (0.650,0.6728)
  {Action conditioning};
\fill[black!5] (0.015,0.4693) rectangle (0.983,0.4822);
\node[inner sep=0,font=\sffamily\bfseries\fontsize{6.15pt}{6.6pt}\selectfont] at (0.5,0.4758)
  {Some models take an ego action as input. Others predict ego motion jointly with the scene.};
\end{scope}
\end{tikzpicture}
\caption{\textbf{Driving world models and the three axes of this Review.}
\textbf{a}, A driving policy selects an action. A world model predicts how the scene will evolve.
\textbf{b}, In this action-conditioned example, an encoder estimates the current state, a transition predicts the next state and a readout produces the output. Action conditioning and recursive rollout can be tested separately.
\textbf{c}, The three levels of representation comprise observations, scene states (entities and geometry) and latent states.
\textbf{d}, Drive-OccWorld illustrates how representation, rollout and system role are related. It recursively updates a latent bird's-eye-view state and decodes occupancy to compare candidate trajectories.}\label{fig:overview}
\end{figure*}

In this Review, we examine how driving world models represent future states, how they predict the evolution of a traffic scene and how their predictions are used in autonomous driving (Fig.~\ref{fig:overview}). We discuss how the choice of representation affects which prediction errors can be detected and how different rollout mechanisms influence their accumulation over time. We distinguish two capabilities that require separate evaluation, namely predicting how the environment responds to alternative actions and continuing a rollout from previously predicted states without new observations. Finally, we consider the implications of these capabilities for simulation, planning and real-time deployment.
% Give the overview figure and its caption a dedicated page.

\section{Definition, components and capability criteria of~driving~world~models}\label{sec:definition}

A driving world model uses past observations to predict how a traffic scene will evolve. In model-based reinforcement learning, agents use predicted outcomes to plan or learn a policy\cite{schmidhuber1990world,sutton1991dyna} (Fig.~\ref{fig:overview}a). In Ha and Schmidhuber's \textit{World Models}\cite{ha2018world}, the vision module (V) encodes each image as a vector $z_t$ and the memory module (M) summarises past experience in a recurrent state $h_t$. The controller (C) uses $(z_t,h_t)$ to select an action. Given this state and action, M predicts a distribution over $z_{t+1}$. PlaNet uses learned latent dynamics for online planning, whereas Dreamer learns a policy from trajectories imagined in latent space\cite{hafner2019planet,hafner2020dreamer}.

Driving can be modelled as a partially observable Markov decision process (POMDP)\cite{paden2016survey}. For example, a lorry may obscure part of a queue from the camera on an approaching vehicle. Let $s_t$ denote the state of the ego vehicle and its surroundings, $a_t$ the action taken and $o_t$ the sensor observation. With additive noise, the state transition and observation equations take the form\cite{sarkka2023filtering,hafner2019planet}
\begin{gather}
s_{t+1}=f(s_t,a_t)+w_t, \label{eq:transition}\\
o_t=h(s_t)+v_t.\label{eq:observation}
\end{gather}
In equation~\eqref{eq:transition}, $f$ describes how the scene evolves and $w_t$ represents process noise. In equation~\eqref{eq:observation}, $h$ maps the scene to the quantities measured by the sensors and $v_t$ represents measurement noise.

A model can infer a predictive state from observations and past actions. Some models also accept a candidate ego action (Fig.~\ref{fig:overview}b). For these models, an encoder $E$, learned transition $F$ and readout $R_\ell$ at level $\ell$ give
\begin{equation}
\hat{s}_t=E(o_{\leq t},a_{<t}),\qquad
\hat{s}_{t+1}=F(\hat{s}_t,a_t),\qquad
\hat{y}^{(\ell)}_{t+1}=R_\ell(\hat{s}_{t+1}).
\label{eq:readout}
\end{equation}
In equation~\eqref{eq:readout}, $\hat{s}_t$ represents what the model can infer about $s_t$ from the available history. For example, it may encode the likely length of a partly hidden queue. The readout $R_\ell$ maps the predicted state to a future sensor observation, a structured scene state or a latent feature. MILE reconstructs a semantic bird's-eye view from a latent state\cite{hu2022mile}. GAIA-1 predicts discrete image tokens and decodes them into \mbox{video\cite{hu2023gaia1}}. Future features can also be predicted directly (Box~\ref{box:boundaries}).

For a given ego action, other road users may respond in several ways. A model can represent this uncertainty by predicting a distribution over future states. Models that predict ego motion jointly with the scene can omit the candidate action.

Each \emph{prediction-unit call} returns $K$ successive states. For call $m$, let $c^{(m)}$ denote the input context, $\mathbf{a}^{(m)}$ the action sequence, if supplied, and $\hat{\mathbf{s}}^{(m)}=(\hat{s}_{t_m+1},\ldots,\hat{s}_{t_m+K})$ the predicted states. Successive calls start $S$ steps apart, so $t_m=t+(m-1)S$. A rollout of $M$ calls is then written as
\begin{equation}
\begin{aligned}
\hat{\mathbf{s}}^{(m)} &\sim p_\theta(\,\cdot\mid c^{(m)},\mathbf{a}^{(m)}), &&1\leq m\leq M,\\
c^{(m+1)} &= U_S\!\left(c^{(m)},\hat{\mathbf{s}}^{(m)}\right), &&1\leq m<M.
\end{aligned}
\label{eq:recursive-closure}
\end{equation}
Equation~\eqref{eq:recursive-closure} helps distinguish two capabilities (Fig.~\ref{fig:overview}b). \emph{Action conditioning} is the ability to predict a physically plausible change in the scene when only the ego action or trajectory varies. Supplying an action as input does not establish that the model predicts an appropriate response.

\emph{Recursive closure} is the ability to continue a rollout from the model's own predicted states without new observations. In a recursive rollout, $M>1$ and $U_S$ uses those states to form the context for the next call. Predicting several future states in a single call does not test this feedback.

The role of the ego trajectory illustrates this distinction (Table~\ref{tab:per-method-statistics}a). Drive-WM generates a multiview video clip for each candidate trajectory\cite{wang2024drivewm}. Comparing these clips can reveal how the predicted scene changes with the manoeuvre. OccWorld feeds predicted scene tokens back into the model to forecast both occupancy and ego motion\cite{zheng2024occworld}. The trajectory is itself a prediction, so the response to alternative ego actions remains untested in this setting.

How we check a prediction depends on its representation (Fig.~\ref{fig:overview}c). A speed profile can show when a vehicle slows down. In video, this may require tracking the vehicle across frames. A latent prediction usually requires a separate readout or a downstream task.

\begingroup
\tcbset{title after break={Box~\thereviewbox\space |\space Driving world models and related research areas (continued)}}
\begin{reviewboxsingle}{Driving world models and related research areas}\label{box:boundaries}
\textbf{Spatial intelligence.} Spatial intelligence enables a driving system to understand the spatial relationships among road users and their surroundings. Bird's-eye-view (BEV) representations and three-dimensional occupancy grids encode the geometry of a traffic scene\cite{li2022bevformer,wei2023surroundocc}. Neural radiance fields and 3D Gaussian splatting (3DGS) enable scene reconstruction and novel view synthesis\cite{mildenhall2020nerf,kerbl2023gaussians}, whereas 4D Gaussian splatting (4DGS) extends this capability to dynamic scenes\cite{wu20244dgs}. Atlas unifies scene reconstruction and generation through view synthesis, with independent control over camera pose and \mbox{time\cite{atlasteam2026atlas}}. Martel builds on this approach to generate persistent 3D scenes from a single \mbox{image\cite{martelteam2026martel}}. In driving, a further question is how the scene evolves in response to a vehicle’s manoeuvre. \mbox{Drive-OccWorld}, for example, predicts future occupancy and motion given a \mbox{candidate ego trajectory\cite{driveoccworld}}.

\begingroup\interlinepenalty=10000 \textbf{Time-series forecasting.} Time-series forecasting uses historical observations to estimate the future values of one or more variables. In automotive applications, these variables include traffic flow, vehicle speed and power demand\cite{ma2023trafficflow,kim2013battery}. State-space models provide a classical framework for representing temporal dependencies\cite{kalman1960filtering}. Driving world models share many of the underlying principles, including the estimation of the current state from past observations and the prediction of its subsequent \mbox{evolution\cite{hu2022mile}}. The prediction targets can extend to video frames, vehicle trajectories and \mbox{spatial occupancy\cite{finn2016video,hu2021fiery,khurana2023pointcloud}}. Many forecasting methods extrapolate from recorded driving behaviour, although some trajectory predictors also account for how other road users might respond to a proposed ego trajectory\cite{tolstaya2021interactions}. Both forecasting and world modelling can involve \hyperref[subsec:single-multistep]{direct multi-horizon prediction or recursive rollout}\nobreak\cite{bontempi2013forecasting}.\par\endgroup

\textbf{End-to-end driving and world--action models.} End-to-end driving systems learn to map egocentric observations to control commands or planned trajectories\cite{bojarski2016end,hu2023planning,jiang2023vad}. Vision--language models can further support decision-making through scene interpretation and reasoning about possible manoeuvres\cite{tian2024drivevlm}. A world model can contribute to this process by predicting the consequences of a driving action. How these predictions inform planning varies across systems. Drive-WM evaluates candidate trajectories using predicted videos\cite{wang2024drivewm}, whereas LAW uses the prediction of future scene features as a training signal for an end-to-end planner\cite{li2025law}. World--action models such as DriveWAM learn to generate video and actions jointly\cite{shi2026drivewam}. A single driving system can therefore learn both to select actions and to predict how the environment evolves.

\textbf{Driving simulators.} Driving simulators provide interactive and resettable environments for training and evaluating autonomous driving systems. The evolution of a simulated scene can be governed by physical models, traffic rules, learned dynamics or a combination of these approaches. Platforms such as CARLA incorporate engineered models of vehicle dynamics and traffic behaviour\cite{dosovitskiy2017carla,treiber2000traffic}. OASim uses neural rendering to reconstruct recorded driving scenes and supports trajectory editing\cite{yan2024oasim}. In DriveArena, a traffic manager updates the scene in response to the ego trajectory, and a generative model renders the corresponding camera views\cite{yang2024drivearena}. Within such systems, a world model can predict how the environment evolves in response to successive actions. A learned model may also be used solely for rendering, leaving the evolution of traffic to other components of the simulator.
\end{reviewboxsingle}
\endgroup

\section{Three levels of future-state representation}\label{sec:representation}

Driving world models differ in how they represent the future driving environment. Some predict sensor observations, others describe the motion of traffic participants or the spatial occupancy of the scene, and others predict the evolution of learned latent states. We distinguish these three levels according to the model's primary readout (equation~\eqref{eq:readout}), which may differ from the state propagated \mbox{during rollout (Table~\ref{tab:per-method-statistics}a)}.

\begingroup
\subsection{Observation-level prediction}\label{subsec:observation}

Observation-level world models use past sensor data to predict future measurements\nobreak\cite{guan2025initial}. For cameras and LiDAR, the readout in equation~\eqref{eq:readout} can take the form
\[
\hat{o}_{t+1}
= R_{\mathrm{obs}}(\hat{s}_{t+1})
= \begin{cases}
\hat{I}_{t+1}, & \text{camera},\\[4pt]
\bigl\{\hat{\mathbf q}_{t+1}^{(j)}\bigr\}_{j=1}^{N_{t+1}}, & \text{LiDAR}.
\end{cases}
\]
Here, $\hat I_{t+1}$ is a predicted image and $\hat{\mathbf q}_{t+1}^{(j)}\in\mathbb R^3$ is the $j$th of $N_{t+1}$ predicted LiDAR points. Successive predictions yield videos or point-cloud sequences. Some models also take the ego vehicle's actions or planned trajectory as input. These predictions retain much of the visual and geometric detail of the driving environment and can serve as sensor inputs in simulation. However, directly modelling these high-dimensional and often redundant observations can be computationally demanding\nobreak\cite{hu2023gaia1,zhang2024bevworld}.

\begingroup
\subsubsection{Future image and video prediction}\label{subsubsec:video}

Image and video prediction captures the appearance and motion of objects in a driving scene. Predicted videos need to preserve spatial relationships among road users over time and across camera views. \mbox{Delphi\cite{ma2024delphi}}, for example, shares noise across camera views and aligns features over time to improve spatial and temporal consistency.

Autoregressive models differ in the sequences they predict. \mbox{GAIA-1\cite{hu2023gaia1}} predicts visual tokens and uses a diffusion decoder to generate video. \mbox{DrivingGPT\cite{chen2025drivinggpt}} interleaves visual and action tokens to learn scene dynamics and trajectory planning jointly.

The conditions supplied to a video model determine which aspects of a driving scenario can be varied. These include scene geometry, specified through road layouts and three-dimensional bounding boxes in \mbox{DriveDreamer\cite{wang2024drivedreamer}}, and ego motion, specified through driving commands, steering angles or speeds in \mbox{Vista\cite{gao2024vista}}. \mbox{GAIA-2\cite{russell2025gaia2}} combines information about ego motion, other road users and environmental attributes. Conditioning video generation on candidate trajectories also enables their comparison during planning, as in \mbox{Drive-WM\cite{wang2024drivewm}}.

Although video prediction preserves rich visual information, recovering three-dimensional geometry and object motion from the generated images requires accounting for camera motion and perspective. LiDAR provides a complementary source of geometric information through direct range measurements.

\subsubsection{Future point-cloud prediction}\label{subsubsec:pointcloud}

Future point-cloud prediction estimates the three-dimensional measurements that a LiDAR sensor will acquire at subsequent time steps. Unlike images, point clouds provide explicit depth information. Their sparsity, irregular spatial distribution and lack of point-to-point correspondence across successive scans make modelling scene dynamics challenging.

Point-cloud generation and forecasting serve several purposes in autonomous driving. \mbox{LiDARGen\cite{zyrianov2022lidargen}} learns the distribution of LiDAR observations to generate realistic scans. \mbox{Copilot4D\cite{zhang2024copilot4d}} encodes past scans as discrete tokens and uses conditional discrete diffusion to predict future point clouds. \mbox{ViDAR\cite{yang2024vidar}} uses point-cloud forecasting as a self-supervised pretraining task. By predicting future point clouds from past camera images, its visual encoder learns features that capture scene geometry and motion and support downstream detection, prediction and planning.

The point cloud recorded at any given time depends on the geometry of the scene, the sensor pose and the sampling pattern. Khurana et~al.\nobreak\cite{khurana2023pointcloud} exploit this relationship by rendering future point clouds from predicted four-dimensional occupancy fields. Their approach illustrates how sensor observations can provide supervision for learning the underlying spatial and temporal structure of a driving scene.\par
\endgroup

\subsection{Scene-level prediction}\label{subsec:scene}

Scene-level models describe the future driving environment in terms of individual road users or the space they occupy. At a road junction, for example, an entity-level model can predict the trajectory of each approaching vehicle. A geometry-level model can estimate which parts of the junction are likely to be occupied at successive time steps.

\noindent\textbf{Entity-level prediction.}

The state of an individual road user can be described by its position, velocity and heading. For a scene containing multiple road users, the predicted states at time $t+1$ can be expressed as
\[
\begin{aligned}
\hat{\mathcal X}_{t+1}
&= R_{\mathrm{ent}}(\hat{s}_{t+1})
 = \bigl\{\hat{x}_{t+1}^{(i)}\bigr\}_{i\in\mathcal I_{t+1}},\\[4pt]
\hat{x}_{t+1}^{(i)}
&= \bigl(\hat{\mathbf p}_{t+1}^{(i)},\hat{\mathbf v}_{t+1}^{(i)},\hat{\psi}_{t+1}^{(i)}\bigr).
\end{aligned}
\]
Here, $\mathcal I_{t+1}$ indexes the road users present in the predicted scene, and $\mathbf p$, $\mathbf v$ and $\psi$ denote position, velocity and heading, respectively. The sequence of predicted positions for each road user defines its \mbox{future trajectory.}

A road user may follow several plausible trajectories from the same initial state. Wayformer combines map information and the motion histories of multiple road users through an attention mechanism to predict these alternatives\nobreak\cite{wayformer}. MTR uses learned motion queries to identify possible intentions and progressively refine the corresponding trajectories\nobreak\cite{mtr}.

The motion of one road user often depends on that of others. A trajectory that appears plausible for an individual vehicle may conflict with the predicted trajectory of another. MTR++ accounts for interactions among road users through a shared scene representation and mutually guided intention queries\nobreak\cite{mtrpp}. MotionLM models the joint distribution of future trajectories by autoregressively generating interleaved sequences of discrete motion tokens\nobreak\cite{motionlm}.

In interactive traffic simulation, road users can adjust their behaviour as the scene evolves. TrafficBots conditions each agent's policy on its destination and a latent variable representing driving style\nobreak\cite{trafficbots}. \mbox{TrafficSim} repeatedly applies a joint policy to the evolving traffic scene during simulation\nobreak\cite{trafficsim}. At the city scale, SceneDiffuser++ also models traffic signals and the arrival and departure of road users\nobreak\cite{scenediffuserpp}.

Interactive simulation also enables the generation of safety-critical scenarios that are rarely encountered in recorded driving data. CCDiff uses a graph of interactions among road users to guide the diffusion process\nobreak\cite{ccdiff}. Adv-BMT starts from a specified hazardous state and simulates backwards to reconstruct the sequence of events that could have led to it\nobreak\cite{advbmt}.

\noindent\textbf{Geometry-level prediction.}

Collision avoidance and motion planning depend on the spatial extent of obstacles and the free space between them. A common representation of this spatial information is a probabilistic occupancy field,
\[
\begin{aligned}
\hat{\mathcal O}_{t+1} &= R_{\mathrm{geo}}(\hat{s}_{t+1}),\\[4pt]
\hat{\mathcal O}_{t+1} &\colon \Omega \to [0,1].
\end{aligned}
\]
For a location $\mathbf r$ in the spatial domain $\Omega\subseteq\mathbb R^3$, $\hat{\mathcal O}_{t+1}(\mathbf r)$ gives the probability that this location will be occupied at time $t+1$. Semantic labels and motion vectors can further describe what occupies the region and how it moves.

LiDAR measurements provide a means of learning occupancy fields without requiring individual object annotations. Differentiable raycasting allows predicted occupancy to be rendered into LiDAR ranges and compared with recorded measurements\nobreak\cite{draycast}. UnO uses the free space along each laser ray and the occupied region near its return to learn a continuous field that can be queried at arbitrary locations in space and time\nobreak\cite{uno}. Occ4cast extends occupancy prediction to regions occluded from the sensor and forecasts how occupancy evolves\nobreak\cite{occ4cast}. DIO further decomposes a continuous 4D occupancy--flow field into scene-level and instance-level components, linking occupied regions to individual objects\nobreak\cite{dio}.

In an ego-centred grid, even a stationary roadside barrier changes position as the vehicle advances. A shared coordinate frame helps distinguish ego motion from object motion. \mbox{Occupancy Flow Fields} associates an occupancy probability with a motion vector in each grid cell to describe the movement of road users\nobreak\cite{off}. COME separates the evolution of the surrounding scene from changes in viewpoint caused by ego motion\nobreak\cite{come}.

Much of the driving environment remains unchanged between successive observations. I\textsuperscript{2}-World exploits this property by separately encoding spatial structure within each frame and temporal changes across frames\nobreak\cite{i2world}. ResWorld uses differences between successive bird's-eye-view (BEV) features to predict the future spatial distribution of moving objects\nobreak\cite{resworld}. In streaming occupancy estimation, GaussianWorld updates a scene represented by 3D Gaussians as new observations become available, accounting for static structures, moving objects and newly visible regions\nobreak\cite{gaussianworld}.

\begingroup\interlinepenalty=10000 Occupancy prediction and trajectory planning can inform one another. DynamicCity generates 4D occupancy sequences conditioned on driving commands or trajectories\nobreak\cite{dynamiccity}, and \mbox{SparseWorld-TC} predicts occupancy from planned ego motion using a sparse spatial representation\nobreak\cite{sparseworldtc}. These predictions can also guide trajectory selection and refinement. \mbox{Drive-OccWorld} uses predicted occupancy to evaluate candidate trajectories\nobreak\cite{driveoccworld}. OccDriver refines each candidate using its predicted occupancy flow\nobreak\cite{occdriver}, and SeerDrive iteratively updates both future BEV representations and \mbox{planned trajectories\nobreak\cite{seerdrive}}.\par\endgroup

The distinction between entity-level and geometry-level predictions becomes apparent when considering prediction errors. At a road junction, exchanging the identities of two vehicles during prediction could leave the occupied regions unchanged while producing incorrect trajectories for both vehicles. Conversely, an occupancy field can represent an obstacle even when it has not been identified and tracked as a separate object. How accurately its boundaries can be resolved depends in part on the spatial resolution of the field.

\subsection{Latent-level prediction}\label{subsec:latent}

A driving world model can predict the features that a visual encoder would extract from a future image. LAW, for example, uses the current scene representation and the planned ego trajectory to predict these features. During training, it compares them with features extracted from the next recorded frame\nobreak\cite{li2025law}.

In latent-level prediction, the target is itself a learned representation. Two common forms are a continuous feature vector and a sequence of discrete tokens,
\[
\begin{aligned}
\hat z_{t+1} &= R_{\mathrm{lat}}(\hat{s}_{t+1}),\\[4pt]
\hat z_{t+1} &\in
\begin{cases}
\mathbb R^d, & \text{continuous features},\\[3pt]
\mathcal V^L, & \text{discrete tokens}.
\end{cases}
\end{aligned}
\]
Here, $d$ is the feature dimension, $\mathcal V$ the token vocabulary and $L$ the sequence length. When the state propagated during rollout is itself the prediction target, $R_{\mathrm{lat}}$ can be the identity map.

Features or tokens arranged on a grid can preserve the spatial layout of a scene. A recurrent state can also retain information about how the scene has evolved. MILE and Think2Drive combine recurrent memory with a stochastic component that allows the model to represent several possible futures for a given history and ego action\nobreak\cite{hu2022mile,li2024think2drive}.

Compression can limit the model’s ability to distinguish between driving situations. A latent state may preserve a vehicle’s distance from a junction while losing information about its approach speed. This loss can impair the prediction of when the vehicle will reach the junction.

The training objective influences which information the model retains. MILE uses the same latent state to imitate expert driving and reconstruct a semantic bird's-eye view\nobreak\cite{hu2022mile}. Think2Drive trains a driving policy on imagined trajectories using predicted rewards and episode termination signals\nobreak\cite{li2024think2drive}. Latent predictions can also help a planner evaluate action sequences\nobreak\cite{hansen2024tdmpc2}, refine a proposed action\nobreak\cite{xiao2025latentdriver} or retrieve \mbox{candidate trajectories\cite{yang2026autojepa}}.

Decoding serves different purposes. In DriveWorld, predicting occupancy and ego actions helps the model learn a representation for downstream tasks\nobreak\cite{min2024driveworld}. In other models, the decoded observations or scene states are the primary outputs\nobreak\cite{zheng2024occworld,zhang2024bevworld,zhang2024copilot4d}. Table~\ref{tab:per-method-statistics}a therefore classifies Copilot4D by its predicted point clouds and OccWorld by its predicted occupancy, although both use discrete tokens internally.

\begingroup\interlinepenalty=10000 Accurate reconstruction of road geometry can coexist with errors in predicted vehicle motion. Discrepancies between decoded and recorded trajectories may arise during encoding, state prediction or decoding.\par\endgroup

\endgroup
\begin{table*}[p]
\caption{\textbf{Representations, rollout mechanisms and system roles of driving world models.}}
\label{tab:per-method-statistics}\label{tab:axis-grid}\label{tab:prior-surveys}
\reviewtable
\reviewpanel{a | Predictions, ego actions and rollout mechanisms in 21 driving world models.}
\noindent\begin{tabular*}{\linewidth}{@{\extracolsep{\fill}}>{\raggedright\arraybackslash}p{30.031mm}>{\raggedright\arraybackslash}p{20.421mm}>{\raggedright\arraybackslash}p{20.019mm}>{\raggedright\arraybackslash}p{21.822mm}>{\raggedright\arraybackslash}p{12.8mm}>{\raggedright\arraybackslash}p{28.928mm}>{\raggedright\arraybackslash}p{20.021mm}@{}}
\toprule\addlinespace[1.25pt]
\textbf{Model and dataset} & \textbf{Primary output} & \textbf{Internal state} & \textbf{Ego-action input} & \textbf{Action-\newline response test} & \textbf{Rollout mechanism} & \textbf{Prediction horizon} \\
\addlinespace[0.7pt]\midrule\addlinespace[1.1pt]
\multicolumn{7}{@{}l@{}}{\color{Accent}\textbf{Observation level --- images and video}} \\
\addlinespace[0.7pt]
\mbox{\href{https://arxiv.org/html/2309.17080}{\textbf{GAIA-1}}\,\cite{hu2023gaia1}}\newline {\reviewdetail Wayve} & Video frames & Discrete image tokens & Speed and curvature (optional) & Q & Autoregressive tokens, diffusion decoder & Minutes in free generation \\
\addlinespace[0.7pt]
\mbox{\href{https://doi.org/10.1007/978-3-031-73195-2_4}{\textbf{DriveDreamer}}\,\cite{wang2024drivedreamer}}\newline {\reviewdetail nuScenes} & Video and driving actions & Road and object features & Velocity and yaw angle & Q & Recurrent layout prediction, then diffusion & 16 video frames \\
\addlinespace[0.7pt]
\mbox{\href{https://doi.org/10.1109/CVPR52733.2024.01397}{\textbf{Drive-WM}}\,\cite{wang2024drivewm}}\newline {\reviewdetail nuScenes} & Multiview video & Multiview video latents & Candidate trajectory & Q & Direct clip prediction & 8-frame training clips \\
\addlinespace[0.7pt]
\mbox{\href{https://papers.nips.cc/paper_files/paper/2024/hash/a6a066fb44f2fe0d36cf740c873b8890-Abstract-Conference.html}{\textbf{Vista}}\,\cite{gao2024vista}}\newline {\reviewdetail OpenDV, nuScenes, Waymo} & Video frames & Continuous video latents & Command, goal, trajectory or controls & T + Q & Blockwise recursive rollout & 2.5\,s clips, 15\,s example \\
\addlinespace[0.7pt]
\mbox{\href{https://doi.org/10.1007/978-3-032-31583-0_19}{\textbf{DrivingWorld}}\,\cite{hu2024drivingworld}}\newline {\reviewdetail nuPlan, nuScenes, private data} & Video and ego poses & Image and pose tokens & Optional ego trajectory & Q & Autoregression across frames and tokens & Over 40\,s in examples \\
\addlinespace[0.7pt]
\mbox{\href{https://papers.nips.cc/paper_files/paper/2025/hash/f502981cbe221d857ad409450a7917c3-Abstract-Conference.html}{\textbf{ReSim}}\,\cite{yang2025resim}}\newline {\reviewdetail OpenDV, NAVSIM, CARLA, Waymo} & Video frames & Video latents & Waypoints and optional command & T + I & Clips with policy feedback & 4\,s clips, 30\,s example \\
\addlinespace[0.8pt]
\multicolumn{7}{@{}l@{}}{\color{Accent}\textbf{Observation level --- point clouds}} \\
\addlinespace[0.7pt]
\mbox{\href{https://proceedings.iclr.cc/paper_files/paper/2024/hash/1d41343cf93afd6456db3d1820ce1a58-Abstract-Conference.html}{\textbf{Copilot4D}}\,\cite{zhang2024copilot4d}}\newline {\reviewdetail nuScenes, KITTI, Argoverse~2} & LiDAR scans & Discrete BEV tokens & Future ego poses & Q & Autoregressive scans via discrete diffusion & 1 and 3\,s \\
\addlinespace[0.7pt]
\mbox{\href{https://doi.org/10.1109/ICCV51701.2025.02582}{\textbf{HERMES}}\,\cite{zhou2025hermes}}\newline {\reviewdetail nuScenes, OmniDrive} & Point clouds and text & BEV features and world queries & Planned positions and headings & Q & Direct prediction at multiple times & 3\,s \\
\addlinespace[0.7pt]
\mbox{\href{https://doi.org/10.1609/aaai.v40i22.38905}{\textbf{LiDARCrafter}}\,\cite{liang2026lidarcrafter}}\newline {\reviewdetail nuScenes} & LiDAR sequences & Range images and 3D layouts & Ego poses for warping & NR & Iterated warping and diffusion & 5 frames for object motion \\
\addlinespace[0.8pt]
\multicolumn{7}{@{}l@{}}{\color{Accent}\textbf{Scene level --- entities and interactions}} \\
\addlinespace[0.7pt]
\mbox{\href{https://doi.org/10.1109/icra48891.2023.10161243}{\textbf{TrafficBots}}\,\cite{trafficbots}}\newline {\reviewdetail WOMD} & Agent trajectories & Agent histories, goals and driving styles & Ego state in shared scene & NR & Recurrent policies and vehicle dynamics & 8\,s \\
\addlinespace[0.7pt]
\mbox{\href{https://doi.org/10.1007/978-3-031-72946-1_22}{\textbf{GUMP}}\,\cite{hu2024gump}}\newline {\reviewdetail WOMD, nuPlan} & Agent states & Discrete agent tokens & Policy-generated ego states & I & Autoregressive state prediction & 8\,s simulation, 4\,s planning \\
\addlinespace[0.7pt]
\mbox{\href{https://openaccess.thecvf.com/content/CVPR2025/papers/Tan_SceneDiffuser_City-Scale_Traffic_Simulation_via_a_Generative_World_Model_CVPR_2025_paper.pdf}{\textbf{SceneDiffuser++}}\,\cite{scenediffuserpp}}\newline {\reviewdetail WOMD-XLMap} & Agent motion, entry, exit and signal states & Agent and signal tensors, validity masks & Motion from a planner & I & Joint diffusion with replanning & 60\,s simulation \\
\addlinespace[0.8pt]
\multicolumn{7}{@{}l@{}}{\color{Accent}\textbf{Scene level --- occupancy and geometry}} \\
\addlinespace[0.7pt]
\mbox{\href{https://doi.org/10.1007/978-3-031-72624-8_4}{\textbf{OccWorld}}\,\cite{zheng2024occworld}}\newline {\reviewdetail Occ3D-nuScenes} & Occupancy and ego trajectory & Scene and ego tokens & None (ego motion predicted) & N/A & Autoregressive scene and ego tokens & 3\,s \\
\addlinespace[0.7pt]
\mbox{\href{https://doi.org/10.1609/aaai.v39i9.33010}{\textbf{Drive-OccWorld}}\,\cite{driveoccworld}}\newline {\reviewdetail nuScenes, nuScenes-Occupancy, Lyft Level~5} & Occupancy, flow and ego trajectory & BEV memory queue & Velocity, steering, trajectory or command & Q & Recursive BEV prediction & 2\,s (nuScenes), 0.8\,s (Lyft), 3\,s planning \\
\addlinespace[0.7pt]
\mbox{\href{https://arxiv.org/html/2603.28887v1}{\textbf{OccSim}}\,\cite{occsim2026}}\newline {\reviewdetail Occ3D-nuScenes, UniOcc} & Static occupancy and vehicle layouts & Spatial occupancy latents & Velocity and yaw rate & NR & Motion-compensated occupancy rollout & 3{,}000 frames (static map) \\
\addlinespace[0.8pt]
\multicolumn{7}{@{}l@{}}{\color{Accent}\textbf{Latent-level prediction}} \\
\addlinespace[0.7pt]
\mbox{\href{https://papers.nips.cc/paper_files/paper/2022/hash/827cb489449ea216e4a257c47e407d18-Abstract-Conference.html}{\textbf{MILE}}\,\cite{hu2022mile}}\newline {\reviewdetail CARLA} & Latent states and controls & Recurrent and stochastic states & Acceleration and steering & NR & Recursive latent prediction & 8\,s example \\
\addlinespace[0.7pt]
\mbox{\href{https://www.ecva.net/papers/eccv_2024/papers_ECCV/papers/06129.pdf}{\textbf{Think2Drive}}\,\cite{li2024think2drive}}\newline {\reviewdetail CARLA Leaderboard v2} & Latent states, rewards and termination & Recurrent and stochastic states & Discrete controls & NR & Latent rollouts for policy learning & 15-step returns, 50-step example \\
\addlinespace[0.7pt]
\mbox{\href{https://doi.org/10.1109/CVPR52733.2024.01470}{\textbf{DriveWorld}}\,\cite{min2024driveworld}}\newline {\reviewdetail nuScenes, OpenScene} & Scene features for downstream tasks & Dynamic memory and static features & Predicted velocity and steering & NR & Recursive latent prediction in pretraining & 4 steps (2\,s) \\
\addlinespace[0.7pt]
\mbox{\href{https://proceedings.iclr.cc/paper_files/paper/2025/hash/6aa4967920e495e90aeeaa3acf18d019-Abstract-Conference.html}{\textbf{LAW}}\,\cite{li2025law}}\newline {\reviewdetail nuScenes, NAVSIM, CARLA} & Future scene features & Image or BEV features & Predicted trajectory & NR & Direct or two-step recursive prediction & 0.5, 1.5 or 3\,s (direct), 1.5\,$\rightarrow$\,3\,s (recursive) \\
\addlinespace[0.7pt]
\mbox{\href{https://openaccess.thecvf.com/content/CVPR2026/html/Zhu_DLWM_Dual_Latent_World_Models_enable_Holistic_Gaussian-centric_Pre-training_in_CVPR_2026_paper.html}{\textbf{DLWM}}\,\cite{zhu2026dlwm}}\newline {\reviewdetail nuScenes, SurroundOcc} & Future BEV features & 3D Gaussians and scene queries & Ego motion or predicted trajectory & NR & Direct latent and recursive occupancy prediction & Next frame, 3\,s for occupancy \\
\addlinespace[0.7pt]
\mbox{\href{https://arxiv.org/html/2607.29031v1}{\textbf{Auto-JEPA}}\,\cite{yang2026autojepa}}\newline {\reviewdetail NAVSIM v1 and v2} & Latent driving intent & Trajectory embeddings & Motion history and route command & N/A & Intent prediction, trajectory retrieval & 4\,s ego trajectory \\
\addlinespace[0.7pt]\bottomrule\end{tabular*}\par
\vskip3pt
\reviewpanel{b | System roles of driving world models and how their predictions are used.}
\noindent\begin{tabular*}{\linewidth}{@{\extracolsep{\fill}}>{\raggedright\arraybackslash}p{23.410mm}>{\raggedright\arraybackslash}p{37.114mm}>{\raggedright\arraybackslash}p{36.216mm}>{\raggedright\arraybackslash}p{59.319mm}@{}}
\toprule\addlinespace[1.25pt]
\textbf{System role} & \textbf{Use of predictions} & \textbf{Representative models} & \textbf{Key evaluation question} \\
\addlinespace[0.8pt]\midrule\addlinespace[0.8pt]
\textbf{Data generation} & Generate scenes and sensor data & \mbox{GAIA-1}, \mbox{Vista}, \mbox{LiDARCrafter} & Do samples cover the target scenarios and retain their key features? \\
\addlinespace[0.8pt]
 & Augment training data & \mbox{DriveDreamer}, \mbox{OccSim} & Do synthetic data improve performance on real test data? \\
\addlinespace[1.19pt]
\midrule[0.28pt]
\addlinespace[1.19pt]
\textbf{Interactive simulation} & Simulate other road users & \mbox{TrafficBots}, \mbox{GUMP}, \mbox{SceneDiffuser++} & Do other road users respond plausibly to a change in ego action? \\
\addlinespace[0.8pt]
 & Feed images back to the policy & \mbox{ReSim} & Can the policy follow a route in closed loop using generated images? \\
\addlinespace[1.19pt]
\midrule[0.28pt]
\addlinespace[1.19pt]
\textbf{Planning and policy learning} & Predict or retrieve ego trajectories & \mbox{DriveDreamer}, \mbox{DrivingWorld}, \mbox{OccWorld}, \mbox{ReSim}, \mbox{Auto-JEPA}, \mbox{SceneDiffuser++} & Are the trajectories consistent with the traffic scene and the intended route? \\
\addlinespace[0.8pt]
 & Score or select candidate actions & \mbox{Drive-WM}, \mbox{Vista}, \mbox{ReSim}, \mbox{GUMP}, \mbox{Drive-OccWorld} & Can the model distinguish the effects of different manoeuvres? \\
\addlinespace[0.8pt]
 & Learn a policy by imitation or from simulated experience & \mbox{MILE}, \mbox{Think2Drive}, \mbox{GUMP} & How well does the policy perform in an independent closed-loop test? \\
\addlinespace[1.19pt]
\midrule[0.28pt]
\addlinespace[1.19pt]
\textbf{Predictive representation learning} & Transfer predictive features & \mbox{DriveWorld}, \mbox{DLWM} & Does pretraining help perception, prediction or planning in matched tests? \\
\addlinespace[0.8pt]
 & Use future-state prediction as an auxiliary task when training a planner & \mbox{LAW}, \mbox{DLWM} & Does the auxiliary task improve the same planner’s performance? \\
\addlinespace[0.7pt]\bottomrule\end{tabular*}\par
\vskip3pt
\reviewpanel{c | Previous reviews of driving world models and questions addressed in this Review.}
\noindent\begin{tabular*}{\linewidth}{@{\extracolsep{\fill}}>{\raggedright\arraybackslash}p{33.234mm}>{\raggedright\arraybackslash}p{44.045mm}>{\raggedright\arraybackslash}p{80.081mm}@{}}
\toprule\addlinespace[1.25pt]
\textbf{Previous reviews} & \textbf{Main focus} & \textbf{Questions addressed in this Review} \\
\addlinespace[0.8pt]\midrule\addlinespace[0.8pt]
\mbox{\href{https://arxiv.org/abs/2411.02914}{Fu et~al.}\,\cite{fu2024interplay}} & Video generation and world modelling & How can we test \hyperref[sec:definition]{action conditioning and recursive rollout} separately in video models? \\
\addlinespace[0.8pt]
\mbox{\href{https://doi.org/10.1109/TIV.2024.3398357}{Guan et~al.}\,\cite{guan2025initial}}, \mbox{\href{https://journal.hep.com.cn/fcs/EN/10.1007/s11704-026-60102-1}{Tu et~al.}\,\cite{tu2026role}} & Future-state representations and their applications & Which \hyperref[subsec:representation-tradeoffs]{prediction errors} can we detect using sensor measurements, annotations or reconstructed scenes? \\
\addlinespace[0.8pt]
\mbox{\href{https://arxiv.org/abs/2501.11260}{Feng et~al.}\,\cite{feng2025survey}}, \mbox{\href{https://doi.org/10.2139/ssrn.6827179}{Huang et~al.}\,\cite{huang2026future}} & Future generation, planning and their interaction & How do tests of ego trajectory prediction differ from tests of \hyperref[subsec:system-roles]{manoeuvre selection}? \\
\addlinespace[0.8pt]
\mbox{\href{https://doi.org/10.36227/techrxiv.176523308.84756413/v1}{Jia et~al.}\,\cite{jia2025robust}} & Robustness of driving world models & \hyperref[subsec:long-horizon]{How long do predictions remain reliable} for a given task and evaluation protocol? \\
\addlinespace[0.8pt]
\mbox{\href{https://arxiv.org/abs/2603.09086}{Zeng~and~Dong}\,\cite{zeng2026latent}} & Latent representations and their evaluation & How can we assess whether \hyperref[subsec:latent]{latent predictions} retain the information needed for driving decisions? \\
\addlinespace[0.8pt]
\mbox{\href{https://doi.org/10.3390/app15168986}{Chen~and~Liu}\,\cite{chen2025connected}}, \mbox{\href{https://arxiv.org/abs/2606.13840}{Hu et~al.}\,\cite{hu2026multiagent}} & Connected driving and shared world models & Can an onboard world model deliver the predictions needed for a driving decision before the \hyperref[subsec:runtime]{control deadline}? \\
\addlinespace[0.7pt]\bottomrule\end{tabular*}\par
\vskip3pt
{\RaggedRight\reviewdetail
\textbf{a}, Q, qualitative intervention. T, trajectory adherence. I, interactive simulation. NR, no direct test reported. N/A, not applicable (no candidate ego action for scene prediction). Reported horizons describe tasks or examples, without establishing reliability.\par\vskip1.2pt
\textbf{b}, Models may serve several roles. Vista scores actions offline. We assign no downstream role here to Copilot4D or HERMES.\par BEV, bird’s-eye view. LiDAR, light detection and ranging. WOMD, Waymo Open Motion Dataset.\par}
\end{table*}

\subsection{Trade-offs across the three levels}\label{subsec:representation-tradeoffs}

The choice of representation affects both the information available to a driving system and how readily prediction errors can be identified. Predicted images and LiDAR scans preserve rich sensory detail and can be compared directly with recorded observations\nobreak\cite{hu2023gaia1,gao2024vista,zhang2024copilot4d}. Extracting the motion of individual vehicles or the space available for driving, however, requires further processing. Trajectories and occupancy maps provide this information more directly\nobreak\cite{driveoccworld,trafficbots}, although their accuracy is constrained by the spatial resolution, object categories and quality of the reference annotations\nobreak\cite{zheng2024occworld,tian2023occ3d}.

Latent representations allow a world model to predict future states without reconstructing the full sensor observations at every step\nobreak\cite{li2024think2drive}. This can reduce the computational cost of prediction, although the information retained in the latent state is more difficult to assess independently\nobreak\cite{hu2022mile,li2025law}. In practice, these representations are often combined. Drive-OccWorld, for example, propagates a latent BEV representation and decodes future occupancy to evaluate candidate trajectories\nobreak\cite{driveoccworld}. The representation used to describe a future scene can therefore differ from the state used to predict its subsequent evolution.

\clearpage
\section{Future rollout mechanisms of driving world models}\label{sec:rollout}

\subsection{Single-call prediction and recursive rollout}\label{subsec:single-multistep}

\begin{figure*}[!t]
\centering
% Remove the white margins so the artwork aligns with the caption, as in Fig. 3.
\begin{tikzpicture}
\node[anchor=south west,inner sep=0,outer sep=0] (rolloutfig) at (0,0)
  {\includegraphics[trim=6bp 6bp 3bp 5.5bp,clip,width=\linewidth]{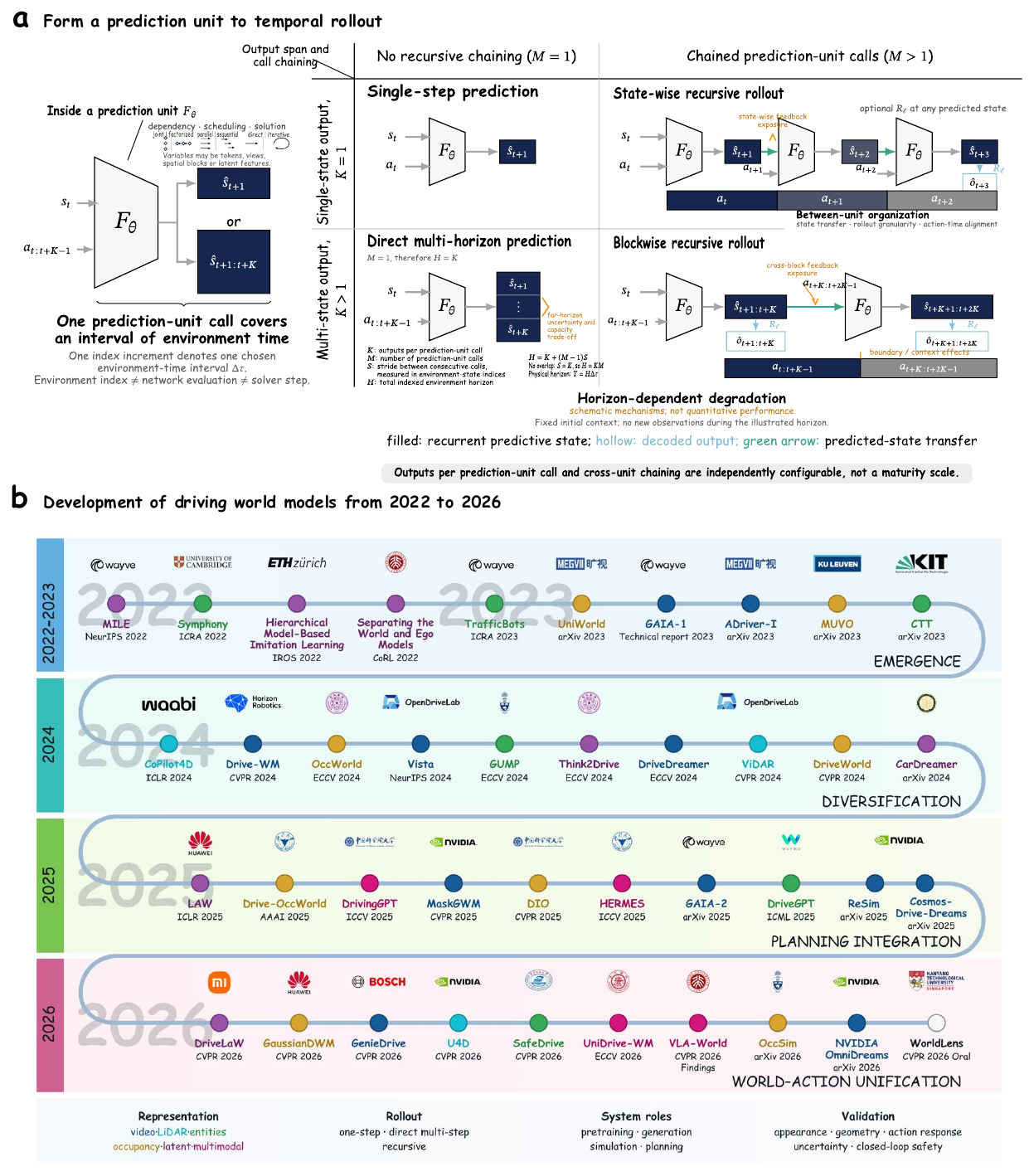}};
\begin{scope}[x={(rolloutfig.south east)},y={(rolloutfig.north west)}]
% Correct the panel heading and harmonise the key with the terms in the text.
\fill[white] (0.029,0.977) rectangle (0.390,0.998);
\node[anchor=west,inner sep=0,font=\sffamily\bfseries\fontsize{8pt}{9pt}\selectfont] at (0.033,0.987)
  {From a prediction unit to temporal rollout};
\definecolor{RolloutLegend}{RGB}{247,250,253}
\fill[RolloutLegend] (0.026,0.0003) rectangle (0.979,0.056);
\foreach \x/\heading in {0.124/Representation,0.318/Rollout,0.594/System roles,0.869/Validation}{
  \node[inner sep=0,font=\sffamily\bfseries\fontsize{6.1pt}{6.5pt}\selectfont,text=Ink] at (\x,0.043){\heading};}
\begin{scope}[every node/.style={inner sep=0,align=center,font=\sffamily\fontsize{5.35pt}{5.8pt}\selectfont}]
\node at (0.124,0.021){observations $\cdot$ scene states\\latent states};
\node at (0.318,0.021){single-step $\cdot$ direct multi-horizon\\recursive rollout};
\node at (0.594,0.021){data generation $\cdot$ interactive simulation\\planning and policy learning $\cdot$ predictive representation learning};
\node at (0.869,0.021){appearance $\cdot$ geometry $\cdot$ action response\\uncertainty $\cdot$ closed-loop safety};
\end{scope}
\end{scope}
\end{tikzpicture}
\caption{\textbf{Temporal rollout mechanisms and development of driving world models, 2022--2026.} \textbf{a}, A prediction unit returns $K$ states per call. One call ($M=1$) produces a single-step or direct multi-horizon prediction. With feedback of generated states, multiple calls ($M>1$) yield state-wise ($K=1$) or blockwise ($K>1$) recursive rollout. The stride $S$ sets the spacing between calls. The diagrams illustrate possible error propagation. \textbf{b}, The timeline groups selected methods by emergence (2022--2023), diversification of representations and roles (2024), planning integration (2025) and joint world--action modelling (2026). Dates refer to publication or, where unavailable, the first public preprint.}\label{fig:system-integration}
\end{figure*}

Driving world models can predict several future states in a single call or use their own predictions to extend the rollout\nobreak\cite{bontempi2013forecasting}. Following equation~\eqref{eq:recursive-closure}, we denote the number of states predicted per call by $K$ and the number of calls by $M$. A single call ($M=1$) produces either a single-step prediction ($K=1$) or a direct multi-horizon prediction ($K>1$) (Fig.~\ref{fig:system-integration}a). Recursive rollout requires multiple calls ($M>1$) in which predicted states provide the context for subsequent predictions without new observations. The rollout can proceed state by state ($K=1$) or in blocks ($K>1$).

Let $\Delta\tau$ denote the time between successive states and $S$ the stride between calls. For $1\leq S\leq K$, the rollout spans $H$ time steps and covers a prediction horizon $T$ given by
\[
H=K+(M-1)S,\qquad T=H\Delta\tau.
\]
Successive blocks overlap when $S<K$ and cover $KM$ consecutive steps when $S=K$.

MILE and Think2Drive recursively predict latent states\nobreak\cite{hu2022mile,li2024think2drive} (Fig.~\ref{fig:system-integration}b). Vista uses the last three frames of each predicted video clip to condition the next\nobreak\cite{gao2024vista}, whereas GAIA-2 extends its predictions through overlapping temporal windows\nobreak\cite{russell2025gaia2}. In both cases, errors in earlier predictions can propagate \mbox{to subsequent clips}.

Recursive rollout can use a fixed action sequence (\emph{open loop}) or a policy that selects actions from predicted states (\emph{closed loop}). During \emph{free-running} prediction, the model uses its own outputs as inputs, whereas \emph{teacher forcing} provides ground-truth states. In receding-horizon control, as in PlaNet\nobreak\cite{hafner2019planet}, the controller replans whenever a new observation becomes available.

\subsection{Computational structure within a prediction unit}\label{subsec:single-transition}

Dependencies between outputs constrain parallel computation within a prediction unit. GAIA-1 predicts image tokens sequentially\nobreak\cite{hu2023gaia1}, whereas Drive-WM first generates reference-view videos and then synthesises intermediate views\nobreak\cite{wang2024drivewm}. In GAIA-2, the network jointly estimates the latent velocity field across the prediction window at each solver step, although successive steps depend on one another\nobreak\cite{russell2025gaia2,lipman2023flow}.

Predicting a single future state ($K=1$) may require several network evaluations. Epona, for example, uses multiple sampling steps to generate each video frame\nobreak\cite{zhang2025epona}. Vista uses 50 DDIM steps to generate a single video clip\nobreak\cite{gao2024vista,song2021ddim}. These steps refine the same clip, whereas feeding its final frames into the next call extends the prediction horizon. In robotic manipulation tasks, DriftWorld generates future frames in a single forward pass\nobreak\cite{lu2026driftworld}. The number of inference steps alone therefore gives little indication of how far ahead a model predicts.

\subsection{Linking successive prediction calls}\label{subsec:rollout-chain}

A prediction unit can generate one or more future states in a single call. Extending the rollout requires the model to carry information forward and, in action-conditioned models, to align subsequent actions with the predicted states.

\emph{Information passed between calls.} Vista uses predicted video frames as context for the next call\nobreak\cite{gao2024vista}. Think2Drive instead carries information forward in a recurrent latent state\nobreak\cite{li2024think2drive}, avoiding the need to decode and re-encode observations at each step. Retaining a longer history can increase memory requirements. DriveWAM limits this cost by storing selected video and action features in a bounded key--value \mbox{cache\cite{shi2026drivewam}}.

\emph{Block length and stride.} HorizonDrive predicts a block of $K$ frames from recent latent states and advances its sliding window by the same number of frames ($S=K$)\nobreak\cite{zhang2026horizondrive}. When prediction blocks overlap ($S<K$), each subsequent call adds only $S$ new time points, extending the prediction horizon by $S\Delta\tau$.

\emph{Timing of action inputs.} Epona uses the action between successive frames to predict the next frame\nobreak\cite{zhang2025epona}, whereas HorizonDrive receives a sequence of controls for the entire prediction block\nobreak\cite{zhang2026horizondrive}. The control inputs can therefore vary from frame to frame even when several frames are predicted in a single call.

\subsection{Error propagation and detection in long-horizon rollouts}
\label{subsec:long-horizon}

The same feedback that extends a rollout can also propagate prediction errors. When a model uses a predicted state as input to the next call, errors in that state may persist over subsequent steps (\emph{state feedback}). In closed-loop simulation, an inaccurate prediction may also influence the action selected by the planner, which in turn affects subsequent predictions (\emph{action feedback}).

As errors accumulate, the states encountered during rollout may increasingly differ from those observed during training. HorizonDrive addresses this discrepancy through scheduled rollout recovery\nobreak\cite{zhang2026horizondrive}. During training, it replaces parts of the observed history with model predictions while retaining the recorded future frames as targets.

Assessing whether such training reduces drift requires measures that can detect errors as they emerge. A vehicle may briefly disappear, change identity or respond too late while the overall scene remains visually plausible. Fréchet Video Distance (FVD) can be more sensitive to the visual quality of individual frames than to inconsistencies between them\nobreak\cite{ge2024contentbias}.

The errors that can be detected depend on the model’s outputs. In Genesis, for example, vehicle positions can be compared across jointly generated video and LiDAR sequences\nobreak\cite{guo2025genesis}. Agreement between the two modalities, however, cannot rule out a shared error. For latent predictions, discrepancies observed after decoding may arise from the learned state transition, the decoder or both\nobreak\cite{zeng2026latent}.

Where reference data are available, prediction accuracy can be tracked over time. On Occ3D, \mbox{OccWorld-O} uses reference 3D occupancy as input and achieves a mean intersection over union (mIoU) of 25.78\%~at~1\,s, 15.14\%~at~2\,s and 10.51\%~at~3\,s\nobreak\cite{zheng2024occworld,tian2023occ3d}. How long these predictions remain useful depends on the accuracy required for the task.

The prediction horizon $T$ describes how far ahead a model predicts. We define the \emph{credible rollout horizon} as the longest tested interval from the start of a rollout during which all task-specific measures remain within predefined limits, given a specified evaluation protocol and reference data. The first violation of any limit bounds this horizon. If all measures remain within their limits, the evidence extends only to the end of the test.

\section{Evaluation framework and system roles of driving world models}
\label{sec:evaluation}

The same prediction can be useful for one task and inadequate for another. A video of a braking manoeuvre may supply a training example. To test a planner in an interactive simulator, we also need to know how surrounding traffic responds when the planner brakes earlier or later. The data define the encounters available for study. The protocol specifies which actions can vary. The metric and its reference determine which errors the test can detect.

\subsection{Benchmark data and evaluation protocols}\label{subsec:evaluation-data}\label{subsec:evaluation-protocols}

A recorded driving scene can provide several kinds of reference data (Table~\ref{tab:evaluation-resources}a). Predicted images and LiDAR scans can be compared with subsequent observations in KITTI, \mbox{KITTI-360} and nuScenes\nobreak\cite{geiger2012kitti,liao2021kitti360,caesar2020nuscenes}. For the braking manoeuvre described above, vehicle trajectories reveal how soon the following vehicle began to slow down. Such trajectories are available in nuScenes, the Waymo Open Motion Dataset, Argoverse~2 and Lyft Level~5\nobreak\cite{caesar2020nuscenes,ettinger2021womd,wilson2023argoverse2,kesten2020lyft}.

Evaluating the space occupied by a vehicle requires a geometric reference. Occ3D and OpenScene provide voxel-level occupancy annotations reconstructed from sensor observations\nobreak\cite{tian2023occ3d,opendrivelab2023openscene}. In one of the Cam4DOcc tasks, occupied space is approximated by annotated 3D bounding boxes\nobreak\cite{ma2024cam4docc}. UniOcc additionally provides voxel-level flow annotations to capture how occupied regions move over time\nobreak\cite{wang2025uniocc}. The way these labels are constructed affects which geometric errors can be measured.

WorldSimBench, DrivingGen and WorldLens assess the visual quality of generated videos alongside adherence to instructions or trajectories\nobreak\cite{qin2024worldsimbench,zhou2026drivinggen,liang2025worldlens}. \mbox{ACT-Bench} estimates ego motion from generated videos to check whether the requested action was followed\nobreak\cite{arai2024actbench}. A prescribed trajectory provides a reference for ego motion. If it differs from the recorded trajectory, however, the responses of other road users to that manoeuvre remain unobserved. WOSAC assesses the realism of simulated traffic\nobreak\cite{montali2023wosac}, whereas \mbox{ReactSim-Bench} examines how surrounding vehicles respond when the ego vehicle deviates from its \mbox{recorded trajectory\nobreak\cite{zhang2026reactsimbench}}.

When a world model supports planning, evaluation also extends to the decisions made from its predictions. NAVSIM~v1 evaluates planned trajectories over 4\,s while surrounding vehicles follow their recorded paths\nobreak\cite{dauner2024navsim}. NAVSIM~v2 incorporates precomputed follow-up scenes to approximate the effects of earlier decisions\nobreak\cite{cao2025navsimv2}. The CARLA Leaderboard and Bench2Drive evaluate driving over successive planning and control cycles in simulation\nobreak\cite{carlaleaderboard,jia2024bench2drive}. In both closed-loop settings of nuPlan, the planner can respond to surrounding traffic. The two settings differ in whether other vehicles follow recorded trajectories or respond to the ego vehicle’s actions\nobreak\cite{karnchanachari2024nuplan}.

\subsection{Metrics, reference evidence and judges}\label{subsec:evaluation-metrics}\label{subsec:evaluation-comparability}

In closed-loop simulation, the planner’s actions influence subsequent observations. Driving performance therefore depends on both the planner and the world model. Route completion measures the fraction of the planned route travelled. In WorldLens, mean route completion ranged from 6.89\% to 13.51\% across the five world models evaluated. The Arena Driving Score further accounts for driving quality by weighting route completion according to the safety and comfort of the planned motion\nobreak\cite{liang2025worldlens}.

The interpretation of a trajectory error depends on which trajectories are compared (Table~\ref{tab:evaluation-resources}a). In open loop, WorldLens compares the trajectories a planner produces from recorded and generated videos to assess planning consistency\nobreak\cite{liang2025worldlens}. \mbox{ACT-Bench} compares the prescribed ego trajectory with the one estimated from the generated video to assess action following. Average displacement error (ADE) measures the mean distance between corresponding waypoints and can capture deviations that final displacement error (FDE) alone may miss\nobreak\cite{arai2024actbench}.

Accurate prediction of ego motion can coexist with errors in the surrounding scene. In occupancy forecasting, geometric intersection over union (IoU) measures the overlap between predicted and annotated occupied regions. An incorrect semantic label can leave this overlap unchanged. Mean IoU (mIoU) accounts for such errors by averaging IoU across semantic classes\nobreak\cite{ma2024cam4docc,wang2025uniocc}.

For generated videos, peak signal-to-noise ratio (PSNR) measures pixel-level agreement between corresponding frames\nobreak\cite{liang2025worldlens}, whereas FVD compares distributions of video features\nobreak\cite{zhou2026drivinggen}. Neither directly measures how realistic an individual video appears to a human observer. Automated judges such as \mbox{WorldLens-Agent} are trained to approximate human assessments\nobreak\cite{liang2025worldlens}. In WorldSimBench, the Pearson correlation with human ratings of driving videos was 0.60 for the Human Preference Evaluator (HPE) and 0.28 for \mbox{GPT-4o}\nobreak\cite{qin2024worldsimbench}.

Within a benchmark, model rankings can vary with the metric (Table~\ref{tab:evaluation-measures}b). On DrivingGen’s ego-conditioned track, \mbox{Wan2.2-I2V} achieved the lowest FVD, whereas Vista achieved the lowest ADE\nobreak\cite{zhou2026drivinggen}. In WorldLens, MagicDrive-V2 had the highest open-loop planning score and RLGF the highest mean route completion in closed loop\nobreak\cite{liang2025worldlens}. Neither ranking establishes the \emph{credible rollout horizon}. For a braking manoeuvre, this would require tracking errors in the gap and relative speed over time against limits set for the task.

% Companion to Table 1. Panel a links each task to its reference and metric.
% Panel b contains only published values within each benchmark.
\begin{table*}[p]
\caption{\textbf{Benchmarks and metrics for driving world models.}}
\label{tab:evaluation-resources}\label{tab:evaluation-measures}
\reviewtable
\newcommand{\evgap}{\addlinespace[9.7pt]}
\newcommand{\evblock}[1]{\multicolumn{4}{@{}l@{}}{\textcolor{Accent}{\textbf{#1}}}\\\addlinespace[2pt]}
\newcommand{\evsep}{\addlinespace[3.2pt]\midrule[0.28pt]\addlinespace[3pt]}
\newcommand{\evname}[2]{\mbox{#1\cite{#2}}}
\newcommand{\evup}{\nobreak\thinspace$\uparrow$}
\newcommand{\evdown}{\nobreak\thinspace$\downarrow$}
\reviewpanel{a | Tasks and evaluation protocols.}
\noindent\begin{tabular*}{\linewidth}{@{\extracolsep{\fill}}>{\raggedright\arraybackslash}p{28.5mm}>{\raggedright\arraybackslash}p{39.5mm}>{\raggedright\arraybackslash}p{51.5mm}>{\raggedright\arraybackslash}p{32mm}@{}}
\toprule\addlinespace[3pt]
\textbf{Evaluation task} & \textbf{Dataset or benchmark} & \textbf{Reference data or feedback} & \textbf{Selected metrics} \\
\addlinespace[2.6pt]\midrule\addlinespace[3pt]
\evblock{Prediction from recorded driving scenes}
LiDAR forecasting & \evname{KITTI}{geiger2012kitti}, \evname{KITTI-360}{liao2021kitti360}, \evname{nuScenes}{caesar2020nuscenes}, \evname{WOD}{sun2020waymo} & Predicted and recorded LiDAR scans at the same time & Chamfer distance\evdown\cite{khurana2023pointcloud,zhang2024copilot4d} \\
\evgap
Motion forecasting & \evname{WOMD}{ettinger2021womd}, \evname{Argoverse~2}{wilson2023argoverse2}, \evname{Lyft Level~5}{kesten2020lyft}, nuScenes & Predicted trajectories and recorded tracks of individual road users & minADE\evdown, minFDE\evdown\ (WOMD) \\
\evgap
Occupancy forecasting & \evname{Occ3D}{tian2023occ3d}, \evname{OpenScene}{opendrivelab2023openscene}, \evname{UniOcc}{wang2025uniocc} & Voxel occupancy and semantic labels reconstructed from sensor data & IoU\evup, mIoU\evup \\
\evgap
Instance prediction & \evname{Cam4DOcc}{ma2024cam4docc} & Occupied voxels and instance identities tracked across successive frames & Video panoptic quality\evup\cite{kim2020videopanoptic} \\
\evsep
\evblock{Video generation, action following and traffic simulation}
Frame reconstruction & \evname{WorldLens}{liang2025worldlens} & Matched input and re-rendered frames & PSNR\evup \\
\evgap
Video generation & \evname{DrivingGen}{zhou2026drivinggen} & Feature distributions of generated and recorded videos & FVD\evdown \\
\evgap
Video quality ratings & \evname{WorldSimBench}{qin2024worldsimbench} (driving) & HPE and human ratings of the same clips & Pearson’s $r$\evup \\
\evgap
Action following & \evname{ACT-Bench}{arai2024actbench}, DrivingGen & Prescribed ego trajectory and motion estimated from generated video & ADE\evdown\ (both),\newline FDE\evdown\ (ACT-Bench) \\
\evgap
Traffic realism & \evname{WOSAC}{montali2023wosac} & Recorded speeds and accelerations compared with simulated distributions & Likelihood scores\evup \\
\evgap
Traffic response & \evname{ReactSim-Bench}{zhang2026reactsimbench} & Simulated responses of other vehicles to a change in the ego trajectory & Collision count\evdown,\newline off-road rate\evdown \\
\evsep
\evblock{Planning and closed-loop driving}
Plan consistency & WorldLens (open loop) & Trajectories from the same planner using recorded and generated videos & Displacement error\evdown \\
\evgap
Plan quality & WorldLens (open loop) & Plans from generated videos evaluated in non-reactive traffic & Open-loop PDMS\evup \\
\evgap
 & \evname{NAVSIM~v1}{dauner2024navsim} & Recorded traffic during a 4-s simulation of the planned trajectory & PDMS\evup \\
\evgap
 & \evname{NAVSIM~v2}{cao2025navsimv2} & Follow-up scenes weighted by distance to the simulated ego endpoint & EPDMS\evup \\
\evgap
Closed-loop planning & \evname{nuPlan}{karnchanachari2024nuplan} & Repeated planning with recorded or reactive traffic & Route progress\evup,\newline at-fault collisions\evdown \\
\evgap
Route following & \evname{CARLA Leaderboard~2.0}{carlaleaderboard} & Successive observations as the policy drives a simulated route & Route completion\evup,\newline driving score\evup \\
\evgap
 & \evname{Bench2Drive}{jia2024bench2drive} & Short CARLA routes designed to test individual driving skills & Success rate\evup,\newline driving score\evup \\
\evgap
 & WorldLens (closed loop) & New video generated after each planning decision & Route completion\evup,\newline Arena Driving Score\evup \\
\evsep
\textcolor{Accent}{\textbf{Training strategy}} & \textcolor{Accent}{\textbf{Study}} & \textcolor{Accent}{\textbf{Training condition}} & \textcolor{Accent}{\textbf{Downstream metric}} \\
\addlinespace[2.7pt]
Synthetic data & \evname{SimWorld}{li2025simworld} & Pretraining with synthetic images & Detection mAP\evup \\
\evgap
 & \evname{Drive\,\&\,Gen}{wang2025drivegen} & Fine-tuning with generated videos & Planning ADE at 5\,s\evdown \\
\evgap
Predictive learning & \evname{DriveWorld}{min2024driveworld} & Predictive pretraining of the encoder & Detection mAP\evup \\
\evgap
 & \evname{LAW}{li2025law} & Auxiliary prediction of future features & Planning $L_2$ error\evdown \\
\addlinespace[3pt]\bottomrule
\end{tabular*}\par
\vskip8pt

\reviewpanel{b | Model comparisons within two benchmarks.}
\newcommand{\evscoregap}{\addlinespace[4.9pt]}
\newcommand{\evscorehead}{\addlinespace[2.5pt]\midrule[0.28pt]\addlinespace[2.5pt]}
\noindent\begin{minipage}[t]{0.444\linewidth}
\begin{tabular*}{\linewidth}{@{\extracolsep{\fill}}lrr@{}}
\toprule\addlinespace[2.7pt]
\multicolumn{3}{@{}l@{}}{\textbf{DrivingGen}\cite{zhou2026drivinggen}\enspace Ego-conditioned video} \\
\evscorehead
\textbf{Model} & \shortstack[r]{Video fidelity\\[-0.5pt]\textbf{FVD}\evdown} & \shortstack[r]{Action following\\[-0.5pt]\textbf{ADE}\evdown} \\
\evscorehead
Wan2.2-I2V & \textbf{194.4} & 27.39 \\
\evscoregap
Cosmos-Predict2 & 260.5 & 22.38 \\
\evscoregap
CogVideoX & 307.1 & 32.67 \\
\evscoregap
Vista & 392.8 & \textbf{19.70} \\
\evscoregap
UniFuture & 654.6 & 20.21 \\
\addlinespace[2.6pt]\bottomrule
\end{tabular*}
\end{minipage}\hfill%
\begin{minipage}[t]{0.516\linewidth}
\begin{tabular*}{\linewidth}{@{\extracolsep{\fill}}lrr@{}}
\toprule\addlinespace[2.7pt]
\multicolumn{3}{@{}l@{}}{\textbf{WorldLens}\cite{liang2025worldlens}\enspace Planning from generated video} \\
\evscorehead
\textbf{Model} & \shortstack[r]{Open loop\\[-0.5pt]\textbf{PDMS (\%)}\evup} & \shortstack[r]{Closed loop\\[-0.5pt]\textbf{Route completion (\%)}\evup}\\
\evscorehead
MagicDrive-V2 & \textbf{78.91} & 12.31 \\
\evscoregap
RLGF & 78.45 & \textbf{13.51} \\
\evscoregap
DrivingSphere & 76.02 & 11.02 \\
\evscoregap
DreamForge & 75.51 & 10.23 \\
\evscoregap
MagicDrive & 71.23 & 6.89 \\
\addlinespace[2.6pt]\bottomrule
\end{tabular*}
\end{minipage}\par
\vskip5pt
{\RaggedRight\reviewdetail
\textbf{a}, Arrows indicate whether higher ($\uparrow$) or lower ($\downarrow$) values are preferred. \textbf{b}, Values come from Table~3 of DrivingGen and Table~2 of WorldLens. We include all DrivingGen models in the top three for FVD or ADE \mbox{(5 of 14)} and all five WorldLens models tested in closed loop. Bold indicates the best reported value in each column.\par\vskip2pt
ADE, average displacement error. FDE, final displacement error. The prefix min indicates the minimum over candidate trajectories. FVD, Fréchet Video Distance. HPE, Human Preference Evaluator. IoU, intersection over union. mIoU, mean IoU. mAP, mean average precision. PDMS, Predictive Driver Model Score. EPDMS, Extended PDMS. PSNR, peak signal-to-noise ratio. LiDAR, light detection and ranging. WOD, Waymo Open Dataset. WOMD, Waymo Open Motion Dataset. WOSAC, Waymo Open Sim Agents Challenge.\par}
\end{table*}

\subsection{System roles of driving world models}
\label{subsec:system-roles}\label{subsec:downstream-utility}

\begin{figure}[!htbp]
\centering
\begin{tikzpicture}
\node[anchor=south west,inner sep=0,outer sep=0] (roles) at (0,0)
  {\includegraphics[trim=6.3bp 14.7bp 9.6bp 3.2bp,clip,width=\linewidth]{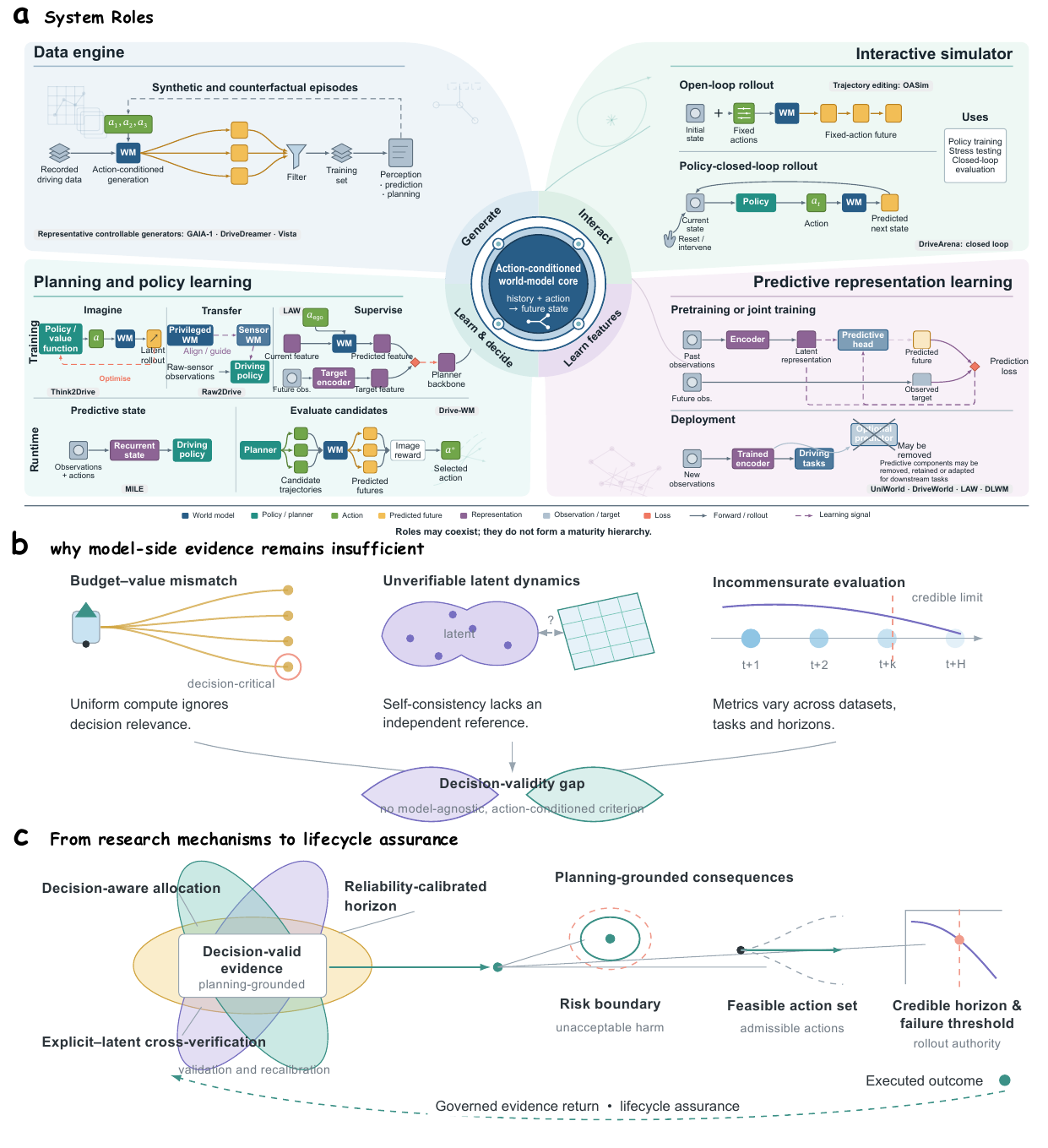}};
\begin{scope}[x={(roles.south east)},y={(roles.north west)},overlay]
\definecolor{DataPanel}{RGB}{235,243,248}
\definecolor{SimulatorPanel}{RGB}{237,248,244}
\fill[DataPanel] (0.019,0.949) rectangle (0.169,0.967);
\node[anchor=west,inner sep=0,font=\sffamily\bfseries\fontsize{7.8pt}{8.2pt}\selectfont,text=Ink] at (0.022,0.958)
  {Data generation};
\fill[SimulatorPanel] (0.789,0.949) rectangle (0.986,0.967);
\node[anchor=east,inner sep=0,font=\sffamily\bfseries\fontsize{7.8pt}{8.2pt}\selectfont,text=Ink] at (0.982,0.958)
  {Interactive simulation};
\end{scope}
\end{tikzpicture}
\caption{\textbf{System roles and evaluation of driving world models.} \textbf{a}, The four roles are data generation, interactive simulation, planning and policy learning, and predictive representation learning. The central example shows a world model that accepts actions. \textbf{b}, Computational demands, the lack of an independent reference for latent states and differences between evaluation protocols complicate comparisons. \textbf{c}, A planner could allocate computation according to the decision at hand and cross-check latent predictions against observable outcomes. Comparing predictions with the consequences of executed actions can guide further evaluation and training.}\label{fig:technology-roadmap}
\end{figure}

How a driving system uses a prediction determines which errors matter most. We distinguish four roles (Table~\ref{tab:axis-grid}b and Fig.~\ref{fig:technology-roadmap}a). Each places different demands on what the model represents and how it predicts the evolution of a scene. A model can serve several roles.

\noindent\textbf{Data generation.} World models can generate samples for offline training and testing. For object detection in individual images, objects need to appear at their annotated locations. SimWorld uses bounding boxes and segmentation masks from a simulator to generate such images\nobreak\cite{li2025simworld}. For a planner that infers motion from video, the relative movement of objects across frames also matters. Drive\,\&\,Gen generates videos conditioned on the road layout, surrounding traffic and ego motion. Fine-tuning a planner on generated videos and then on real footage reduced its 5-s ADE on real driving data relative to fine-tuning on real footage alone\nobreak\cite{wang2025drivegen}.

\FloatBarrier
\noindent\textbf{Interactive simulation.} A driving policy tested on a fixed video cannot alter the sequence of events. In closed-loop simulation, its actions influence what it observes next. For a policy $\pi$ that selects an action from the history of simulated observations $\hat{o}_{\leq t}$, the learned transition and readout in equation~\eqref{eq:readout} form a feedback loop with the policy,
\begin{equation}
\begin{aligned}
a_t &= \pi(\hat{o}_{\leq t}),\\
\hat{s}_{t+1} &= F(\hat{s}_t,a_t),\\
\hat{o}_{t+1} &= R_{\mathrm{obs}}(\hat{s}_{t+1}).
\end{aligned}
\label{eq:simulation-feedback}
\end{equation}
The predicted observation $\hat{o}_{t+1}$ in equation~\eqref{eq:simulation-feedback} informs the next action. ReSim provides this feedback in blocks, generating a video clip for each successive ego trajectory\nobreak\cite{yang2025resim}. GUMP models the interaction at the level of individual road users, updating their motion as the policy controls the ego vehicle\nobreak\cite{hu2024gump}. In either case, the ego vehicle’s own motion can change what the policy observes. Whether other road users respond plausibly to that motion requires separate evaluation\nobreak\cite{zhang2026reactsimbench}.

\noindent\textbf{Planning and policy learning.} A world model can help a planner anticipate the consequences of a manoeuvre before committing to it. The ego trajectory can itself be a prediction, as in OccWorld, which forecasts ego motion jointly with future occupancy\nobreak\cite{zheng2024occworld}. To compare alternative manoeuvres, a planner can supply candidate trajectories as inputs to the world model. ReSim generates a video for each candidate\nobreak\cite{yang2025resim}, whereas WoTE predicts the corresponding BEV states\nobreak\cite{li2025wote}. Given $N$ candidate action sequences $\mathbf{a}_i$ from the same initial scene, a planner can select the candidate with the highest score,
\begin{equation}
i^\star \in \operatorname*{arg\,max}_{1\leq i\leq N}\;
J\!\left(\mathbf{a}_i,\hat{\mathbf{y}}^{(\ell)}_{t+1:t+H}(\mathbf{a}_i)\right).
\label{eq:trajectory-selection}
\end{equation}
In equation~\eqref{eq:trajectory-selection}, $J$ scores each candidate using the predicted sequence over $H$ steps at representation level $\ell$. The number of alternatives $N$ and the number of model calls $M$ along each rollout can vary independently. A planner can therefore compare several manoeuvres even when each future is predicted in a single call.

How the model predicts each future can affect the choice of trajectory. In WoTE, predicting an intermediate BEV state at 2\,s and using it to forecast the state at 4\,s raised the NAVSIM planning score from 84.0 to 85.6 compared with predicting the 4-s state directly\cite{li2025wote}. The final choice also depends on how the planner ranks the candidates. In 30.7\% of the NAVSIM training scenes examined in AutoRSI\cite{yang2026autorsi}, at least one trajectory rejected by DriveSTA scored higher in simulation than the selected trajectory. AutoRSI uses these discrepancies to correct candidate scores in subsequent training rounds.

World models can also help train a driving policy. MILE and Think2Drive both model the evolution of latent states, although their policies learn from different sources. MILE jointly learns scene dynamics and a driving policy from expert demonstrations\nobreak\cite{hu2022mile}. In Think2Drive, the policy selects actions in a learned environment, and the rewards predicted along the resulting trajectories guide policy \mbox{updates\nobreak\cite{li2024think2drive}}. Errors that accumulate during latent rollout can therefore affect the estimated return on which the policy is trained.

\noindent\textbf{Predictive representation learning.} Predicting how a scene will evolve can help an encoder learn which aspects of the current scene to retain. ViDAR pretrains a visual encoder by forecasting future point clouds from camera images\nobreak\cite{yang2024vidar}, whereas DriveWorld uses future occupancy and ego actions as prediction \mbox{targets\nobreak\cite{min2024driveworld}}. Both transfer the resulting representations to perception and planning tasks. Future prediction can also be incorporated directly into planner training. In LAW, the planned ego trajectory conditions the prediction of future scene features. The discrepancy between the predicted features and those extracted from subsequent observations provides an additional learning signal for the planner. On nuScenes, LAW achieved a lower average planning error when trained to predict features 1.5\,s ahead than when the prediction interval was 0.5, 3 or 10\,s\cite{li2025law}. The most useful prediction interval for learning a representation can therefore be shorter than the planning horizon.

\begingroup\interlinepenalty=10000 The consequences of a prediction error become clearer when considering the braking manoeuvre introduced earlier. Suppose a world model predicts that the following vehicle begins to slow down earlier than it actually does. This timing error can be measured from its speed profile or inferred by tracking the vehicle across video frames. As the rollout proceeds, the model may increasingly overestimate the distance between the two vehicles. In simulation, the driving policy then responds to an exaggerated gap. In planning, the same error may make abrupt braking appear safer than it is. An onboard planner also needs this information in time to act.\par\endgroup

\clearpage

\section{Deployment feasibility, safety assurance and future outlook}
\label{sec:deployment}

\subsection{Real-time constraints and simulation-based validation}
\label{subsec:runtime}

How many manoeuvres a planner can compare within a control cycle depends partly on which predictions it can compute in parallel. Successive calls in a recursive rollout depend on earlier predictions, whereas the futures associated with different candidate trajectories can often be predicted simultaneously. In WoTE, for example, the BEV world model evaluates multiple trajectory candidates in parallel. On an \mbox{NVIDIA L20 GPU}, models trained and tested with 64 and 256 candidates had latencies of 17.2 and 18.7\,ms, \mbox{respectively\nobreak\cite{li2025wote}}.

The representation used for planning also affects how much computation is required. \mbox{Adaptive-WAM} extracts candidate trajectories from intermediate features of a video diffusion model without generating the future video. The estimated quality of the trajectory determines whether inference proceeds to deeper layers. On \mbox{NAVSIM~v1}, lowering the early-exit threshold from 90 to 70 reduced mean planning latency from 170 to 112\,ms and PDMS from 90.79 to \mbox{88.49\nobreak\cite{ang2026adaptivewam}}. On board, a world model also shares computing resources with perception, planning and control. Whether the planner consistently meets its control deadline therefore depends on the performance of the complete system.

Interpreting these scores also requires knowing how the benchmark models traffic. In NAVSIM~v1, other vehicles follow their recorded trajectories\cite{dauner2024navsim}. This keeps traffic conditions fixed across alternative plans, although in practice an earlier lane change may prompt another driver to brake.

A merging scenario in ReactSim-Bench illustrates the consequences\cite{zhang2026reactsimbench}. When the ego vehicle merged earlier than recorded, one simulator kept the following vehicle close to its recorded trajectory, resulting in a collision. Another predicted that the driver would slow down enough to avoid it. The recording provides no direct reference for either response. Assessing the reliability of these predictions requires evidence from comparable interactions on the \mbox{road\cite{oefinger2026admissibility}} (Box~\ref{box:certification}).

\begingroup
\begin{reviewboxsingle}{Long-tail scenarios and safety assessment in autonomous driving}\label{box:certification}
\textbf{The long-tail problem.} Motorway merges are common. Comparable examples become harder to find when a car enters a narrow gap, the following vehicle is approaching rapidly and the adjacent lane is occupied. The many combinations of driving conditions that individually occur infrequently make up the \emph{long tail} of driving \mbox{scenarios\nobreak\cite{liu2024rarity}}. In this example, the limited time and space available to avoid a collision make the encounter \emph{safety-critical}.

\textbf{Generating safety-critical scenarios.} A single recording can provide the starting point for many related tests. A world model can simulate how surrounding traffic might have responded had the car merged earlier or later. Such \emph{counterfactual simulations} explore the consequences of manoeuvres that were not executed. Scenarios can also be generated backwards in time. \mbox{Adv-BMT}, for example, starts from a collision and generates plausible sequences of events leading up to \mbox{it\nobreak\cite{advbmt}}.

\textbf{Reliability in rare scenarios.} The scarcity of observations that motivates the use of simulation can also make simulated behaviour difficult to \mbox{validate\nobreak\cite{oefinger2026admissibility,srinivasan2021merging}}. Even a common manoeuvre may fall outside a model’s training distribution if the traffic conditions are unfamiliar. For comparable gaps and relative speeds, recorded trajectories can reveal how often and how soon following drivers brake. A model that systematically predicts earlier braking may make a planner that accepts narrow gaps appear safer than it is.

\textbf{From simulation to real-world risk.} Deliberately testing a planner on merges into narrow gaps can expose weaknesses in its decisions. Estimating the probability of a collision per merge in everyday traffic also requires knowledge of how frequently such situations arise. Accelerated testing methods use \emph{importance sampling} to account for differences between the frequencies of scenarios in testing and in natural \mbox{traffic\nobreak\cite{zhao2017accelerated,feng2021intelligent}}. The resulting estimate still depends on how accurately the world model reproduces the responses of other road users.
\end{reviewboxsingle}
\endgroup

\begingroup
\subsection{Future outlook}\label{subsec:outlook}

We expect world models to play a greater part in how autonomous vehicles learn to drive. On board, we expect their use to be more selective, particularly when the choice of manoeuvre depends on how other road users respond.

\noindent\textbf{General-purpose world models for driving.} I-JEPA learns visual representations by predicting the features of masked image regions\nobreak\cite{assran2023ijepa}. In V-JEPA~2, representations learnt from video can be adapted using robot trajectories to predict the effects of actions\nobreak\cite{assran2025vjepa2}. Knowledge of three-dimensional motion and physical interactions could transfer across vehicles and driving environments. The adaptation of Genie~3 to driving simulation illustrates an early step in this \mbox{direction\cite{jiang2026waymo}}. Driving data will remain particularly valuable for learning how vehicles respond to control inputs and how road users interact. Combining these sources of knowledge could reduce the data needed to adapt to unfamiliar roads.

\noindent\textbf{Hierarchical prediction and decision-making.} Driving decisions often depend on events unfolding over different timescales. A world model could anticipate the formation of a queue over tens of seconds while predicting the relative motion of nearby vehicles in finer detail over the next few \mbox{seconds\cite{fisac2019hierarchical,lecun2026revolution,zhang2026hjepa}}. An emerging queue may prompt the vehicle to slow down, whereas an unexpected lane change may alter the longer-term forecast. Linking these predictions will require identifying which details to retain at each timescale. The \emph{credible rollout horizon} for traffic flow may differ from that for individual vehicle motion.

During training, a policy can learn from simulated encounters that are rare in recorded \mbox{journeys\cite{li2024think2drive,advbmt}}. If the policy can handle familiar situations directly\cite{lecun2026revolution}, the planner could devote more computation to explicit rollouts when the outcome of a manoeuvre is uncertain (Fig.~\ref{fig:technology-roadmap}c).

\noindent\textbf{World models for eco-driving.} World models could bring traffic prediction, motion planning and energy management closer together. Existing approaches use road gradients, traffic signals and preceding vehicles to plan energy-efficient speed \mbox{profiles\cite{peng2026energyefficient,lee2020ecodriving,dong2021enhanced}}. An electric vehicle approaching a signalised junction could compare the consequences of coasting, maintaining its speed or braking. The choice depends both on when the queue is likely to disperse and on how neighbouring vehicles respond to each speed profile.

Slowing down early may avoid a complete stop, but the resulting gap may attract another vehicle into the lane and require further braking. Coupling traffic predictions with models of vehicle dynamics and the electric powertrain would allow a planner to estimate the net energy required for each manoeuvre, including energy recovered during regenerative braking. Whether anticipating these interactions saves energy without compromising safety, journey time or comfort remains an open question.

Controlling the speed of even one vehicle can damp stop-and-go waves in a stream of \mbox{traffic\cite{stern2018dissipation}}. Simulations also suggest that eco-driving at signalised junctions can reduce urban carbon emissions\nobreak\cite{jayawardana2025mitigating}. World models could help assess how coordinating vehicle speeds with traffic signals affects energy use, congestion and throughput across a network.

\noindent\textbf{Learning from real-world interaction.} Discrepancies between predicted and observed behaviour can identify encounters worth reconstructing in simulation. Simulating alternative manoeuvres in these encounters could guide further training of both the world model and the driving \mbox{policy\cite{feng2026stagnation,li2026worldengine}} (Fig.~\ref{fig:technology-roadmap}c).

Vehicle fleets offer an opportunity to study learning from interaction at scale. Each vehicle’s actions shape the experience it acquires\nobreak\cite{silver2025experience}. For example, a vehicle that always waits for a large gap before merging learns little about how other drivers would respond to an earlier \mbox{merge\cite{tang2022interventional}}. Learning to predict the consequences of actions rarely taken remains a fundamental challenge for world models in driving and more broadly in artificial intelligence.

Across the studies reviewed here, the representation determines which prediction errors are observable, the rollout mechanism influences how they accumulate and the system role determines their consequences. A model may follow a prescribed trajectory closely yet misjudge when a following vehicle will brake. For planning, the value of a world model ultimately lies in whether it helps a vehicle anticipate the consequences of a manoeuvre before committing to it.

\endgroup
\clearpage

\begin{nrglossarywide}{Glossary}
\RaggedRight\begin{description}[leftmargin=0pt,style=unboxed,itemsep=0pt,topsep=0pt,parsep=0pt,font=\bfseries]
\item[Action conditioning] The ability to predict a physically plausible change in the scene when the candidate action or trajectory changes and the initial state and other conditions remain fixed.
\item[Action--time alignment] The mapping between an action and the interval of simulated time to which it applies.
\item[AMLAS] Assurance of Machine Learning for Autonomous Systems; a structured process for assembling a safety argument for a learned component from evidence collected across its development lifecycle.
\item[Autoregressive decoding] Generation in which each output element is conditioned on the elements already produced, so that outputs within one call are ordered and sequentially dependent.
\item[Bird's-eye view] A top-down representation of the scene in which the environment is projected onto the ground plane, commonly used for occupancy grids, maps and planning-relevant state. Abbreviated BEV.
\item[Blockwise recursive rollout] Each call returns a block of predicted states that supplies context for a later call.
\item[Chamfer distance] A geometric error measure between two point sets, computed as the average distance from each point in one set to its nearest neighbour in the other; used to score predicted point clouds. Lower values indicate closer agreement.
\item[Codebook quantisation] The mapping of a continuous representation onto a finite dictionary of discrete entries, which converts a sensor observation or latent state into tokens that a discrete generative model can predict.
\item[Conformal prediction] A distribution-free procedure that converts model outputs into prediction sets with a declared coverage probability, valid under an exchangeability assumption on the data.
\item[Credible rollout horizon] The longest tested duration over which all properties required for a task stay within their respective thresholds for a specified protocol and reference.
\item[Denoising diffusion implicit model] A deterministic sampling procedure for diffusion models that reaches a sample in fewer solver steps than ancestral sampling; the step count is a property of the inference configuration.
\item[Diffusion model] A generative model that draws a sample by iteratively denoising a noise variable; in latent diffusion the procedure is applied in a learned latent space.
\item[Direct multi-horizon prediction] A rollout in which a single prediction-unit call returns more than one indexed future state and no further call is chained.
\item[Environment time] The physical time advanced by one increment of the state index, which need not coincide with one network evaluation, one video frame or one solver step.
\item[Flow matching] A generative procedure that learns a velocity field transporting a simple distribution to the data distribution, with samples obtained by numerical integration of that field.
\item[Fréchet distance metrics] Distribution-level similarity scores computed between feature statistics of generated and real data: Fréchet Inception Distance (FID) for images and Fréchet Video Distance (FVD) for clips. Lower values indicate closer aggregate similarity, and neither measures per-sample correctness or action following.
\item[Free-running] A rollout configuration in which model-generated states supply the conditions for later predictions, as opposed to teacher forcing, which supplies ground-truth states.
\item[Future-state representation] The level at which a model's predicted future is expressed and supervised: raw observations, scene-level entities or geometry, or an undecoded latent state. One of the three axes used in this Review.
\item[Intersection over union] The ratio of the overlap to the union of a predicted and a reference region; mean intersection over union (mIoU) averages this ratio over semantic classes. Higher values indicate closer agreement. Abbreviated IoU.
\item[ISO 21448] The road-vehicle standard addressing the safety of the intended functionality, which concerns hazards arising from performance limitations of a function operating as designed.
\item[ISO 26262] The road-vehicle functional-safety standard, which addresses systematic faults introduced during development and random hardware faults arising in operation.
\item[Joint-embedding predictive architecture] A self-supervised architecture that predicts the representation of a masked or future input in a shared embedding space. Abbreviated JEPA.
\item[LiDAR] Light detection and ranging; an active sensor that returns range measurements as a point cloud, giving explicit scene geometry independently of appearance.
\item[Mean average precision] A detection score averaging precision over recall levels and object classes; the nuScenes detection score (NDS) combines mAP with errors in translation, scale, orientation, velocity and attribute. Higher values are better. Abbreviated mAP.
\item[Occupancy grid] A discretisation of space into cells each labelled as free, occupied or unobserved, optionally with a semantic class and a motion flow, providing a geometric scene state without object instantiation.
\item[Open-loop rollout] A rollout in which the action sequence within an imagined trajectory is fixed in advance, independently of whether predicted states are transferred between calls.
\item[Operational design domain] The declared set of operating conditions within which an automated driving function is claimed to perform as specified.
\item[Peak signal-to-noise ratio] A pixel-level reconstruction score derived from the mean squared error between a predicted and a reference frame. Higher values indicate closer pixel agreement, which need not correspond to correct scene dynamics. Abbreviated PSNR.
\item[Policy-closed-loop rollout] A rollout in which actions are updated from observations or states generated earlier in the same imagined trajectory.
\item[Prediction unit] The part of a model that returns one or more future states in a single call, given the current context and, where applicable, an action segment.
\item[Readout] A function that maps a predictive state to an output at a chosen representation level and can be the identity map for a latent prediction.
\item[Recurrent state-space model] A latent dynamics model that carries deterministic and stochastic components in its recurrent state and advances them through a learned transition. Abbreviated RSSM.
\item[Recursive closure] The ability to use model-generated states as context for subsequent calls without new observations. Predicting several future states in a single call does not establish this capability.
\item[Representational collapse] The degenerate outcome in which a learned latent state loses the variation needed to distinguish futures, so that predictions become uninformative while remaining numerically well behaved.
\item[Rollout mechanism] The way environment time is advanced across prediction-unit calls, distinct from the procedure used to solve the conditional distribution within a call. One of the three axes used in this Review.
\item[State-wise recursive rollout] Each call returns a single predicted state that serves as input to the next call.
\item[System role] The purpose a prediction serves in a driving system. The role determines which capabilities need to be tested and what evidence is relevant.
\item[Teacher forcing] A training or evaluation configuration in which ground-truth states supply the conditions for each prediction, so that errors are not propagated between steps.
\item[Video panoptic quality] A score combining segmentation accuracy with instance identity consistency over time, penalising a prediction that segments a scene correctly but fails to maintain object identity across frames. Higher values are better. Abbreviated VPQ.
\end{description}
\end{nrglossarywide}

\clearpage
\begingroup
\reviewreferences
\hyphenation{AutoRSI}
\bibliographystyle{sn-nature}
\bibliography{sn-bibliography}

\begin{thebibliography}{100}
\expandafter\ifx\csname url\endcsname\relax
  \def\url#1{\burl{#1}}\fi
\expandafter\ifx\csname urlprefix\endcsname\relax\def\urlprefix{URL }\fi
\providecommand{\bibinfo}[2]{#2}
\providecommand{\eprint}[2][]{\url{#2}}
\providecommand{\doi}[1]{\url{https://doi.org/#1}}
\bibcommenthead

\bibitem{paden2016survey}
\bibinfo{author}{Paden, B.}, \bibinfo{author}{Cap, M.}, \bibinfo{author}{Yong,
  S.~Z.}, \bibinfo{author}{Yershov, D.} \& \bibinfo{author}{Frazzoli, E.}
\newblock \bibinfo{title}{A survey of motion planning and control techniques
  for self-driving urban vehicles}.
\newblock \emph{\bibinfo{journal}{IEEE Transactions on Intelligent Vehicles}}
  \textbf{\bibinfo{volume}{1}}, \bibinfo{pages}{33--55} (\bibinfo{year}{2016}).

\bibitem{bojarski2016end}
\bibinfo{author}{Bojarski, M.} \emph{et~al.}
\newblock \bibinfo{title}{End to end learning for self-driving cars}
  (\bibinfo{year}{2016}).
\newblock
  \bibinfo{eprint}{{\href{https://arxiv.org/abs/1604.07316}{{arXiv:1604.07316}}}}.

\bibitem{hu2023planning}
\bibinfo{author}{Hu, Y.} \emph{et~al.} \emph{\bibinfo{title}{Planning-oriented
  autonomous driving}}.
\newblock Proceedings of the IEEE/CVF Conference on Computer Vision and Pattern
  Recognition, \bibinfo{pages}{17853--17862} (\bibinfo{year}{2023}).

\bibitem{shi2026drivewam}
\bibinfo{author}{Shi, C.} \emph{et~al.}
\newblock \bibinfo{title}{{DriveWAM}: Video generative priors enable scalable
  world-action modeling for autonomous driving} (\bibinfo{year}{2026}).
\newblock
  \bibinfo{eprint}{{\href{https://arxiv.org/abs/2605.28544}{{arXiv:2605.28544}}}}.

\bibitem{fu2024interplay}
\bibinfo{author}{Fu, A.} \emph{et~al.}
\newblock \bibinfo{title}{Exploring the interplay between video generation and
  world models in autonomous driving: A survey} (\bibinfo{year}{2024}).
\newblock
  \bibinfo{eprint}{{\href{https://arxiv.org/abs/2411.02914}{{arXiv:2411.02914}}}}.

\bibitem{feng2025survey}
\bibinfo{author}{Feng, T.}, \bibinfo{author}{Wang, W.} \&
  \bibinfo{author}{Yang, Y.}
\newblock \bibinfo{title}{A survey of world models for autonomous driving}
  (\bibinfo{year}{2025}).
\newblock
  \bibinfo{eprint}{{\href{https://arxiv.org/abs/2501.11260}{{arXiv:2501.11260}}}}.

\bibitem{guan2025initial}
\bibinfo{author}{Guan, Y.} \emph{et~al.}
\newblock \bibinfo{title}{World models for autonomous driving: An initial
  survey}.
\newblock \emph{\bibinfo{journal}{IEEE Transactions on Intelligent Vehicles}}
  \bibinfo{pages}{1--17} (\bibinfo{year}{2025}).

\bibitem{chen2025connected}
\bibinfo{author}{Chen, N.} \& \bibinfo{author}{Liu, X.}
\newblock \bibinfo{title}{Research on world models for connected automated
  driving: Advances, challenges, and outlook}.
\newblock \emph{\bibinfo{journal}{Applied Sciences}}
  \textbf{\bibinfo{volume}{15}}, \bibinfo{pages}{8986} (\bibinfo{year}{2025}).

\bibitem{jia2025robust}
\bibinfo{author}{Jia, F.} \emph{et~al.}
\newblock \bibinfo{title}{Progressive robustness-aware world models in
  autonomous driving: A review and outlook}.
\newblock \bibinfo{howpublished}{TechRxiv preprint} (\bibinfo{year}{2025}).

\bibitem{tu2026role}
\bibinfo{author}{Tu, S.} \emph{et~al.}
\newblock \bibinfo{title}{The role of world models in shaping autonomous
  driving: A comprehensive survey}.
\newblock \emph{\bibinfo{journal}{Frontiers of Computer Science}}
  (\bibinfo{year}{2026}).

\bibitem{huang2026future}
\bibinfo{author}{Huang, H.} \emph{et~al.}
\newblock \bibinfo{title}{World models for autonomous driving: From future
  generation to decision making}.
\newblock \bibinfo{howpublished}{SSRN working paper} (\bibinfo{year}{2026}).

\bibitem{zeng2026latent}
\bibinfo{author}{Zeng, R.} \& \bibinfo{author}{Dong, Y.}
\newblock \bibinfo{title}{Latent world models for automated driving: A unified
  taxonomy, evaluation framework, and open challenges} (\bibinfo{year}{2026}).
\newblock
  \bibinfo{eprint}{{\href{https://arxiv.org/abs/2603.09086}{{arXiv:2603.09086}}}}.

\bibitem{hu2026multiagent}
\bibinfo{author}{Hu, S.} \emph{et~al.}
\newblock \bibinfo{title}{Multi-agent embodied autonomous driving ({MAEAD}):
  From {V2X} information exchange to shared world models}
  (\bibinfo{year}{2026}).
\newblock
  \bibinfo{eprint}{{\href{https://arxiv.org/abs/2606.13840}{{arXiv:2606.13840}}}}.

\bibitem{schmidhuber1990world}
\bibinfo{author}{Schmidhuber, J.}
\newblock \bibinfo{title}{Making the world differentiable: On using
  self-supervised fully recurrent neural networks for dynamic reinforcement
  learning and planning in non-stationary environments}.
\newblock \bibinfo{type}{Tech. Rep.} \bibinfo{number}{FKI-126-90},
  \bibinfo{institution}{Technische Universit{\"a}t M{\"u}nchen}
  (\bibinfo{year}{1990}).

\bibitem{sutton1991dyna}
\bibinfo{author}{Sutton, R.~S.}
\newblock \bibinfo{title}{Dyna, an integrated architecture for learning,
  planning, and reacting}.
\newblock \emph{\bibinfo{journal}{ACM SIGART Bulletin}}
  \textbf{\bibinfo{volume}{2}}, \bibinfo{pages}{160--163}
  (\bibinfo{year}{1991}).

\bibitem{ha2018world}
\bibinfo{author}{Ha, D.} \& \bibinfo{author}{Schmidhuber, J.}
\newblock \bibinfo{title}{World models} (\bibinfo{year}{2018}).
\newblock
  \bibinfo{eprint}{{\href{https://arxiv.org/abs/1803.10122}{{arXiv:1803.10122}}}}.
\par\nopagebreak\textbf{This paper combines compressed visual representations
  with recurrent latent dynamics and demonstrates that a controller trained
  within a learned world model can transfer to the original environment.}\par

\bibitem{hafner2019planet}
\bibinfo{author}{Hafner, D.} \emph{et~al.} \emph{\bibinfo{title}{Learning
  latent dynamics for planning from pixels}}.
\newblock Proceedings of the 36th International Conference on Machine Learning,
  \bibinfo{pages}{2555--2565} (\bibinfo{year}{2019}).
\par\nopagebreak\textbf{PlaNet learns dynamics from images and selects actions
  by online planning in latent space, using a recurrent state-space model with
  deterministic and stochastic components.}\par

\bibitem{hafner2020dreamer}
\bibinfo{author}{Hafner, D.}, \bibinfo{author}{Lillicrap, T.},
  \bibinfo{author}{Ba, J.} \& \bibinfo{author}{Norouzi, M.}
  \emph{\bibinfo{title}{Dream to control: Learning behaviors by latent
  imagination}}.
\newblock International Conference on Learning Representations
  (\bibinfo{year}{2020}).
\par\nopagebreak\textbf{Dreamer learns behaviour by propagating value gradients
  through imagined latent trajectories, establishing a practical approach to
  policy learning within a learned world model.}\par

\bibitem{sarkka2023filtering}
\bibinfo{author}{S{\"a}rkk{\"a}, S.} \& \bibinfo{author}{Svensson, L.}
\newblock \emph{\bibinfo{title}{Bayesian Filtering and Smoothing}}
  \bibinfo{edition}{2nd} edn (\bibinfo{publisher}{Cambridge University Press},
  \bibinfo{year}{2023}).

\bibitem{hu2022mile}
\bibinfo{author}{Hu, A.} \emph{et~al.} \emph{\bibinfo{title}{Model-based
  imitation learning for urban driving}}.
\newblock Advances in Neural Information Processing Systems,
  Vol.~\bibinfo{volume}{35}, \bibinfo{pages}{20703--20716}
  (\bibinfo{year}{2022}).
\par\nopagebreak\textbf{MILE jointly learns a latent world model and a driving
  policy from offline expert demonstrations, with bird's-eye-view readouts that
  make imagined urban-driving states interpretable.}\par

\bibitem{hu2023gaia1}
\bibinfo{author}{Hu, A.} \emph{et~al.}
\newblock \bibinfo{title}{{GAIA-1}: A generative world model for autonomous
  driving} (\bibinfo{year}{2023}).
\newblock
  \bibinfo{eprint}{{\href{https://arxiv.org/abs/2309.17080}{{arXiv:2309.17080}}}}.
\par\nopagebreak\textbf{GAIA-1 models driving video as a sequence of discrete
  tokens conditioned on video, text and actions, extending generative world
  modelling to controllable driving-scene generation.}\par

\bibitem{wang2024drivewm}
\bibinfo{author}{Wang, Y.} \emph{et~al.} \emph{\bibinfo{title}{Driving into the
  future: Multiview visual forecasting and planning with world model for
  autonomous driving}}.
\newblock Proceedings of the IEEE/CVF Conference on Computer Vision and Pattern
  Recognition, \bibinfo{pages}{14749--14759} (\bibinfo{year}{2024}).
\par\nopagebreak\textbf{Drive-WM generates multiview futures under alternative
  driving manoeuvres and evaluates candidate trajectories using image-based
  rewards, connecting visual world prediction to planning.}\par

\bibitem{zheng2024occworld}
\bibinfo{author}{Zheng, W.} \emph{et~al.} \emph{\bibinfo{title}{{OccWorld}:
  Learning a {3D} occupancy world model for autonomous driving}}.
\newblock Computer Vision -- ECCV 2024, \bibinfo{pages}{55--72}
  (\bibinfo{year}{2024}).
\par\nopagebreak\textbf{OccWorld jointly forecasts future 3D occupancy and ego
  motion through discrete scene tokens, providing a geometric representation of
  scene evolution for driving prediction and planning.}\par

\bibitem{li2022bevformer}
\bibinfo{author}{Li, Z.} \emph{et~al.} \emph{\bibinfo{title}{{BEVFormer}:
  Learning bird's-eye-view representation from multi-camera images via
  spatiotemporal transformers}}.
\newblock Computer Vision -- ECCV 2022, \bibinfo{pages}{1--18}
  (\bibinfo{year}{2022}).

\bibitem{wei2023surroundocc}
\bibinfo{author}{Wei, Y.} \emph{et~al.} \emph{\bibinfo{title}{{SurroundOcc}:
  Multi-camera {3D} occupancy prediction for autonomous driving}}.
\newblock Proceedings of the IEEE/CVF International Conference on Computer
  Vision, \bibinfo{pages}{21729--21740} (\bibinfo{year}{2023}).

\bibitem{mildenhall2020nerf}
\bibinfo{author}{Mildenhall, B.} \emph{et~al.} \emph{\bibinfo{title}{{NeRF}:
  Representing scenes as neural radiance fields for view synthesis}}.
\newblock Computer Vision -- ECCV 2020, \bibinfo{pages}{405--421}
  (\bibinfo{year}{2020}).

\bibitem{kerbl2023gaussians}
\bibinfo{author}{Kerbl, B.}, \bibinfo{author}{Kopanas, G.},
  \bibinfo{author}{Leimk{\"u}hler, T.} \& \bibinfo{author}{Drettakis, G.}
\newblock \bibinfo{title}{{3D Gaussian} splatting for real-time radiance field
  rendering}.
\newblock \emph{\bibinfo{journal}{ACM Transactions on Graphics}}
  \textbf{\bibinfo{volume}{42}}, \bibinfo{pages}{139:1--139:14}
  (\bibinfo{year}{2023}).

\bibitem{wu20244dgs}
\bibinfo{author}{Wu, G.} \emph{et~al.} \emph{\bibinfo{title}{{4D Gaussian}
  splatting for real-time dynamic scene rendering}}.
\newblock Proceedings of the IEEE/CVF Conference on Computer Vision and Pattern
  Recognition, \bibinfo{pages}{20310--20320} (\bibinfo{year}{2024}).

\bibitem{atlasteam2026atlas}
\bibinfo{author}{{Atlas Team}} \emph{et~al.}
\newblock \bibinfo{title}{{Atlas}: Autoregressive view synthesis from
  reconstruction to generation} (\bibinfo{year}{2026}).
\newblock
  \bibinfo{eprint}{{\href{https://arxiv.org/abs/2612.12474}{{arXiv:2612.12474}}}}.

\bibitem{martelteam2026martel}
\bibinfo{author}{{Martel Team}} \emph{et~al.}
\newblock \bibinfo{title}{{Martel}: A persistent {3D} world generator}.
\newblock \bibinfo{type}{Tech. Rep.}, \bibinfo{institution}{World Labs}
  (\bibinfo{year}{2026}).
\newblock \urlprefix\url{https://worldlabs.ai/blog/martel}.

\bibitem{driveoccworld}
\bibinfo{author}{Yang, Y.} \emph{et~al.} \emph{\bibinfo{title}{Driving in the
  occupancy world: Vision-centric {4D} occupancy forecasting and planning via
  world models for autonomous driving}}.
\newblock Proceedings of the AAAI Conference on Artificial Intelligence,
  Vol.~\bibinfo{volume}{39}, \bibinfo{pages}{9327--9335}
  (\bibinfo{year}{2025}).

\bibitem{ma2023trafficflow}
\bibinfo{author}{Ma, D.}, \bibinfo{author}{Zhu, J.}, \bibinfo{author}{Song,
  X.~B.} \& \bibinfo{author}{Wang, X.}
\newblock \bibinfo{title}{Traffic flow and speed forecasting through a
  {Bayesian} deep multi-linear relationship network}.
\newblock \emph{\bibinfo{journal}{Expert Systems with Applications}}
  \textbf{\bibinfo{volume}{213}}, \bibinfo{pages}{119161}
  (\bibinfo{year}{2023}).

\bibitem{kim2013battery}
\bibinfo{author}{Kim, E.}, \bibinfo{author}{Lee, J.} \& \bibinfo{author}{Shin,
  K.~G.} \emph{\bibinfo{title}{Real-time prediction of battery power
  requirements for electric vehicles}}.
\newblock Proceedings of the ACM/IEEE 4th International Conference on
  Cyber-Physical Systems, \bibinfo{pages}{11--20} (\bibinfo{year}{2013}).

\bibitem{kalman1960filtering}
\bibinfo{author}{Kalman, R.~E.}
\newblock \bibinfo{title}{A new approach to linear filtering and prediction
  problems}.
\newblock \emph{\bibinfo{journal}{Journal of Basic Engineering}}
  \textbf{\bibinfo{volume}{82}}, \bibinfo{pages}{35--45}
  (\bibinfo{year}{1960}).

\bibitem{finn2016video}
\bibinfo{author}{Finn, C.}, \bibinfo{author}{Goodfellow, I.} \&
  \bibinfo{author}{Levine, S.} \emph{\bibinfo{title}{Unsupervised learning for
  physical interaction through video prediction}}.
\newblock Advances in Neural Information Processing Systems,
  Vol.~\bibinfo{volume}{29} (\bibinfo{year}{2016}).

\bibitem{hu2021fiery}
\bibinfo{author}{Hu, A.} \emph{et~al.} \emph{\bibinfo{title}{{FIERY}: Future
  instance prediction in bird's-eye view from surround monocular cameras}}.
\newblock Proceedings of the IEEE/CVF International Conference on Computer
  Vision, \bibinfo{pages}{15253--15262} (\bibinfo{year}{2021}).

\bibitem{khurana2023pointcloud}
\bibinfo{author}{Khurana, T.}, \bibinfo{author}{Hu, P.}, \bibinfo{author}{Held,
  D.} \& \bibinfo{author}{Ramanan, D.} \emph{\bibinfo{title}{Point cloud
  forecasting as a proxy for {4D} occupancy forecasting}}.
\newblock Proceedings of the IEEE/CVF Conference on Computer Vision and Pattern
  Recognition, \bibinfo{pages}{1116--1124} (\bibinfo{year}{2023}).

\bibitem{tolstaya2021interactions}
\bibinfo{author}{Tolstaya, E.} \emph{et~al.} \emph{\bibinfo{title}{Identifying
  driver interactions via conditional behavior prediction}}.
\newblock IEEE International Conference on Robotics and Automation,
  \bibinfo{pages}{3473--3479} (\bibinfo{year}{2021}).

\bibitem{bontempi2013forecasting}
\bibinfo{author}{Bontempi, G.}, \bibinfo{author}{Ben~Taieb, S.} \&
  \bibinfo{author}{Le~Borgne, Y.-A.}
\newblock \bibinfo{title}{ in \textit{Machine learning strategies for time
  series forecasting}} Business Intelligence \bibinfo{pages}{62--77}
  (\bibinfo{publisher}{Springer}, \bibinfo{year}{2013}).

\bibitem{jiang2023vad}
\bibinfo{author}{Jiang, B.} \emph{et~al.} \emph{\bibinfo{title}{{VAD}:
  Vectorized scene representation for efficient autonomous driving}}.
\newblock Proceedings of the IEEE/CVF International Conference on Computer
  Vision, \bibinfo{pages}{8340--8350} (\bibinfo{year}{2023}).

\bibitem{tian2024drivevlm}
\bibinfo{author}{Tian, X.} \emph{et~al.} \emph{\bibinfo{title}{{DriveVLM}: The
  convergence of autonomous driving and large vision-language models}}.
\newblock Proceedings of the 8th Conference on Robot Learning, Vol.
  \bibinfo{volume}{270} of \emph{\bibinfo{series}{Proceedings of Machine
  Learning Research}}, \bibinfo{pages}{4698--4726} (\bibinfo{year}{2025}).

\bibitem{li2025law}
\bibinfo{author}{Li, Y.} \emph{et~al.} \emph{\bibinfo{title}{Enhancing
  end-to-end autonomous driving with latent world model}}.
\newblock International Conference on Learning Representations,
  \bibinfo{pages}{42942--42959} (\bibinfo{year}{2025}).

\bibitem{dosovitskiy2017carla}
\bibinfo{author}{Dosovitskiy, A.}, \bibinfo{author}{Ros, G.},
  \bibinfo{author}{Codevilla, F.}, \bibinfo{author}{Lopez, A.} \&
  \bibinfo{author}{Koltun, V.} \emph{\bibinfo{title}{{CARLA}: An open urban
  driving simulator}}.
\newblock Proceedings of the 1st Annual Conference on Robot Learning,
  \bibinfo{pages}{1--16} (\bibinfo{year}{2017}).

\bibitem{treiber2000traffic}
\bibinfo{author}{Treiber, M.}, \bibinfo{author}{Hennecke, A.} \&
  \bibinfo{author}{Helbing, D.}
\newblock \bibinfo{title}{Congested traffic states in empirical observations
  and microscopic simulations}.
\newblock \emph{\bibinfo{journal}{Physical Review E}}
  \textbf{\bibinfo{volume}{62}}, \bibinfo{pages}{1805--1824}
  (\bibinfo{year}{2000}).

\bibitem{yan2024oasim}
\bibinfo{author}{Yan, G.} \emph{et~al.}
\newblock \bibinfo{title}{{OASim}: An open and adaptive simulator based on
  neural rendering for autonomous driving} (\bibinfo{year}{2024}).
\newblock
  \bibinfo{eprint}{{\href{https://arxiv.org/abs/2402.03830}{{arXiv:2402.03830}}}}.

\bibitem{yang2024drivearena}
\bibinfo{author}{Yang, X.} \emph{et~al.} \emph{\bibinfo{title}{{DriveArena}: A
  closed-loop generative simulation platform for autonomous driving}}.
\newblock Proceedings of the IEEE/CVF International Conference on Computer
  Vision, \bibinfo{pages}{26933--26943} (\bibinfo{year}{2025}).

\bibitem{zhang2024bevworld}
\bibinfo{author}{Zhang, Y.} \emph{et~al.}
\newblock \bibinfo{title}{{BEVWorld}: A multimodal world simulator for
  autonomous driving via scene-level {BEV} latents} (\bibinfo{year}{2024}).
\newblock
  \bibinfo{eprint}{{\href{https://arxiv.org/abs/2407.05679}{{arXiv:2407.05679}}}}.

\bibitem{ma2024delphi}
\bibinfo{author}{Ma, E.} \emph{et~al.}
\newblock \bibinfo{title}{Unleashing generalization of end-to-end autonomous
  driving with controllable long video generation} (\bibinfo{year}{2024}).
\newblock
  \bibinfo{eprint}{{\href{https://arxiv.org/abs/2406.01349}{{arXiv:2406.01349}}}}.

\bibitem{chen2025drivinggpt}
\bibinfo{author}{Chen, Y.}, \bibinfo{author}{Wang, Y.} \&
  \bibinfo{author}{Zhang, Z.} \emph{\bibinfo{title}{{DrivingGPT}: Unifying
  driving world modeling and planning with multi-modal autoregressive
  transformers}}.
\newblock Proceedings of the IEEE/CVF International Conference on Computer
  Vision, \bibinfo{pages}{26890--26900} (\bibinfo{year}{2025}).

\bibitem{wang2024drivedreamer}
\bibinfo{author}{Wang, X.} \emph{et~al.} \emph{\bibinfo{title}{{DriveDreamer}:
  Towards real-world-driven world models for autonomous driving}}.
\newblock Computer Vision -- ECCV 2024, \bibinfo{pages}{55--72}
  (\bibinfo{year}{2024}).

\bibitem{gao2024vista}
\bibinfo{author}{Gao, S.} \emph{et~al.} \emph{\bibinfo{title}{{Vista}: A
  generalizable driving world model with high fidelity and versatile
  controllability}}.
\newblock Advances in Neural Information Processing Systems,
  Vol.~\bibinfo{volume}{37}, \bibinfo{pages}{91560--91596}
  (\bibinfo{year}{2024}).

\bibitem{russell2025gaia2}
\bibinfo{author}{Russell, L.} \emph{et~al.}
\newblock \bibinfo{title}{{GAIA-2}: A controllable multi-view generative world
  model for autonomous driving} (\bibinfo{year}{2025}).
\newblock
  \bibinfo{eprint}{{\href{https://arxiv.org/abs/2503.20523}{{arXiv:2503.20523}}}}.

\bibitem{zyrianov2022lidargen}
\bibinfo{author}{Zyrianov, V.}, \bibinfo{author}{Zhu, X.} \&
  \bibinfo{author}{Wang, S.} \emph{\bibinfo{title}{Learning to generate
  realistic {LiDAR} point clouds}}.
\newblock Computer Vision -- ECCV 2022, \bibinfo{pages}{17--35}
  (\bibinfo{year}{2022}).

\bibitem{zhang2024copilot4d}
\bibinfo{author}{Zhang, L.} \emph{et~al.} \emph{\bibinfo{title}{{Copilot4D}:
  Learning unsupervised world models for autonomous driving via discrete
  diffusion}}.
\newblock International Conference on Learning Representations,
  \bibinfo{pages}{7269--7299} (\bibinfo{year}{2024}).
\par\nopagebreak\textbf{Copilot4D tokenizes LiDAR observations and predicts
  future tokens with discrete diffusion, demonstrating a scalable approach to
  world modelling from sparse 3D sensor data.}\par

\bibitem{yang2024vidar}
\bibinfo{author}{Yang, Z.}, \bibinfo{author}{Chen, L.}, \bibinfo{author}{Sun,
  Y.} \& \bibinfo{author}{Li, H.} \emph{\bibinfo{title}{Visual point cloud
  forecasting enables scalable autonomous driving}}.
\newblock Proceedings of the IEEE/CVF Conference on Computer Vision and Pattern
  Recognition, \bibinfo{pages}{14673--14684} (\bibinfo{year}{2024}).

\bibitem{wayformer}
\bibinfo{author}{Nayakanti, N.} \emph{et~al.}
  \emph{\bibinfo{title}{{Wayformer}: Motion forecasting via simple \& efficient
  attention networks}}.
\newblock IEEE International Conference on Robotics and Automation,
  \bibinfo{pages}{2980--2987} (\bibinfo{year}{2023}).

\bibitem{mtr}
\bibinfo{author}{Shi, S.}, \bibinfo{author}{Jiang, L.}, \bibinfo{author}{Dai,
  D.} \& \bibinfo{author}{Schiele, B.} \emph{\bibinfo{title}{Motion transformer
  with global intention localization and local movement refinement}}.
\newblock Advances in Neural Information Processing Systems
  (\bibinfo{year}{2022}).

\bibitem{mtrpp}
\bibinfo{author}{Shi, S.}, \bibinfo{author}{Jiang, L.}, \bibinfo{author}{Dai,
  D.} \& \bibinfo{author}{Schiele, B.}
\newblock \bibinfo{title}{{MTR++}: Multi-agent motion prediction with symmetric
  scene modeling and guided intention querying}.
\newblock \emph{\bibinfo{journal}{IEEE Transactions on Pattern Analysis and
  Machine Intelligence}} \textbf{\bibinfo{volume}{46}},
  \bibinfo{pages}{3955--3971} (\bibinfo{year}{2024}).

\bibitem{motionlm}
\bibinfo{author}{Seff, A.} \emph{et~al.} \emph{\bibinfo{title}{{MotionLM}:
  Multi-agent motion forecasting as language modeling}}.
\newblock Proceedings of the IEEE/CVF International Conference on Computer
  Vision (\bibinfo{year}{2023}).

\bibitem{trafficbots}
\bibinfo{author}{Zhang, Z.}, \bibinfo{author}{Liniger, A.},
  \bibinfo{author}{Dai, D.}, \bibinfo{author}{Yu, F.} \&
  \bibinfo{author}{Van~Gool, L.} \emph{\bibinfo{title}{{TrafficBots}: Towards
  world models for autonomous driving simulation and motion prediction}}.
\newblock IEEE International Conference on Robotics and Automation,
  \bibinfo{pages}{1522--1529} (\bibinfo{year}{2023}).

\bibitem{trafficsim}
\bibinfo{author}{Suo, S.}, \bibinfo{author}{Regalado, S.},
  \bibinfo{author}{Casas, S.} \& \bibinfo{author}{Urtasun, R.}
  \emph{\bibinfo{title}{{TrafficSim}: Learning to simulate realistic
  multi-agent behaviors}}.
\newblock Proceedings of the IEEE/CVF Conference on Computer Vision and Pattern
  Recognition, \bibinfo{pages}{10395--10404} (\bibinfo{year}{2021}).

\bibitem{scenediffuserpp}
\bibinfo{author}{Tan, S.} \emph{et~al.}
  \emph{\bibinfo{title}{{SceneDiffuser++}: City-scale traffic simulation via a
  generative world model}}.
\newblock Proceedings of the IEEE/CVF Conference on Computer Vision and Pattern
  Recognition, \bibinfo{pages}{1570--1580} (\bibinfo{year}{2025}).

\bibitem{ccdiff}
\bibinfo{author}{Lin, H.} \emph{et~al.} \emph{\bibinfo{title}{Causal
  composition diffusion model for closed-loop traffic generation}}.
\newblock Proceedings of the IEEE/CVF Conference on Computer Vision and Pattern
  Recognition, \bibinfo{pages}{27542--27552} (\bibinfo{year}{2025}).

\bibitem{advbmt}
\bibinfo{author}{Liu, Y.}, \bibinfo{author}{Peng, Z.}, \bibinfo{author}{Cui,
  X.} \& \bibinfo{author}{Zhou, B.} \emph{\bibinfo{title}{{Adv-BMT}:
  Bidirectional motion transformer for safety-critical traffic scenario
  generation}}.
\newblock Advances in Neural Information Processing Systems,
  \bibinfo{pages}{61573--61598} (\bibinfo{year}{2025}).

\bibitem{draycast}
\bibinfo{author}{Khurana, T.} \emph{et~al.}
  \emph{\bibinfo{title}{Differentiable raycasting for self-supervised occupancy
  forecasting}}.
\newblock Computer Vision -- ECCV 2022 (\bibinfo{year}{2022}).

\bibitem{uno}
\bibinfo{author}{Agro, B.}, \bibinfo{author}{Sykora, Q.},
  \bibinfo{author}{Casas, S.}, \bibinfo{author}{Gilles, T.} \&
  \bibinfo{author}{Urtasun, R.} \emph{\bibinfo{title}{{UnO}: Unsupervised
  occupancy fields for perception and forecasting}}.
\newblock Proceedings of the IEEE/CVF Conference on Computer Vision and Pattern
  Recognition (\bibinfo{year}{2024}).

\bibitem{occ4cast}
\bibinfo{author}{Liu, X.} \emph{et~al.} \emph{\bibinfo{title}{Lidar-based {4D}
  occupancy completion and forecasting}}.
\newblock IEEE/RSJ International Conference on Intelligent Robots and Systems,
  \bibinfo{pages}{11102--11109} (\bibinfo{year}{2024}).

\bibitem{dio}
\bibinfo{author}{Diehl, C.} \emph{et~al.} \emph{\bibinfo{title}{{DIO}:
  Decomposable implicit {4D} occupancy-flow world model}}.
\newblock Proceedings of the IEEE/CVF Conference on Computer Vision and Pattern
  Recognition, \bibinfo{pages}{27456--27466} (\bibinfo{year}{2025}).

\bibitem{off}
\bibinfo{author}{Mahjourian, R.} \emph{et~al.}
\newblock \bibinfo{title}{Occupancy flow fields for motion forecasting in
  autonomous driving}.
\newblock \emph{\bibinfo{journal}{IEEE Robotics and Automation Letters}}
  \textbf{\bibinfo{volume}{7}}, \bibinfo{pages}{5639--5646}
  (\bibinfo{year}{2022}).

\bibitem{come}
\bibinfo{author}{Shi, Y.} \emph{et~al.} \emph{\bibinfo{title}{{COME}: Adding
  scene-centric forecasting control to occupancy world model}}.
\newblock Advances in Neural Information Processing Systems,
  \bibinfo{pages}{114--140} (\bibinfo{year}{2025}).

\bibitem{i2world}
\bibinfo{author}{Liao, Z.} \emph{et~al.}
  \emph{\bibinfo{title}{{I\textsuperscript{2}-World}: Intra-inter tokenization
  for efficient dynamic {4D} scene forecasting}}.
\newblock Proceedings of the IEEE/CVF International Conference on Computer
  Vision, \bibinfo{pages}{25810--25819} (\bibinfo{year}{2025}).

\bibitem{resworld}
\bibinfo{author}{Zhang, J.} \emph{et~al.} \emph{\bibinfo{title}{{ResWorld}:
  Temporal residual world model for end-to-end autonomous driving}}.
\newblock International Conference on Learning Representations
  (\bibinfo{year}{2026}).

\bibitem{gaussianworld}
\bibinfo{author}{Zuo, S.}, \bibinfo{author}{Zheng, W.}, \bibinfo{author}{Huang,
  Y.}, \bibinfo{author}{Zhou, J.} \& \bibinfo{author}{Lu, J.}
  \emph{\bibinfo{title}{{GaussianWorld}: Gaussian world model for streaming
  {3D} occupancy prediction}}.
\newblock Proceedings of the IEEE/CVF Conference on Computer Vision and Pattern
  Recognition, \bibinfo{pages}{6772--6781} (\bibinfo{year}{2025}).

\bibitem{dynamiccity}
\bibinfo{author}{Bian, H.} \emph{et~al.} \emph{\bibinfo{title}{{DynamicCity}:
  Large-scale {4D} occupancy generation from dynamic scenes}}.
\newblock International Conference on Learning Representations
  (\bibinfo{year}{2025}).

\bibitem{sparseworldtc}
\bibinfo{author}{Du, J.} \emph{et~al.} \emph{\bibinfo{title}{{SparseWorld-TC}:
  Trajectory-conditioned sparse occupancy world model}}.
\newblock Proceedings of the IEEE/CVF Conference on Computer Vision and Pattern
  Recognition (\bibinfo{year}{2026}).

\bibitem{occdriver}
\bibinfo{author}{Liu, H.}, \bibinfo{author}{Huang, Z.} \& \bibinfo{author}{Lv,
  C.} \emph{\bibinfo{title}{{OccDriver}: Future occupancy guided dual-branch
  trajectory planner in autonomous driving}}.
\newblock International Conference on Learning Representations
  (\bibinfo{year}{2026}).

\bibitem{seerdrive}
\bibinfo{author}{Zhang, B.} \emph{et~al.} \emph{\bibinfo{title}{Future-aware
  end-to-end driving: Bidirectional modeling of trajectory planning and scene
  evolution}}.
\newblock Advances in Neural Information Processing Systems,
  \bibinfo{pages}{11358--11383} (\bibinfo{year}{2025}).

\bibitem{li2024think2drive}
\bibinfo{author}{Li, Q.}, \bibinfo{author}{Jia, X.}, \bibinfo{author}{Wang, S.}
  \& \bibinfo{author}{Yan, J.} \emph{\bibinfo{title}{{Think2Drive}: Efficient
  reinforcement learning by thinking with latent world model for autonomous
  driving (in {CARLA-v2})}}.
\newblock Computer Vision -- ECCV 2024, Vol. \bibinfo{volume}{15103},
  \bibinfo{pages}{142--158} (\bibinfo{publisher}{Springer},
  \bibinfo{year}{2024}).
\par\nopagebreak\textbf{Think2Drive uses learned latent dynamics as a neural
  simulator for training a driving planner, demonstrating model-based
  reinforcement learning on the complex scenarios of CARLA Leaderboard v2.}\par

\bibitem{hansen2024tdmpc2}
\bibinfo{author}{Hansen, N.}, \bibinfo{author}{Su, H.} \&
  \bibinfo{author}{Wang, X.} \emph{\bibinfo{title}{{TD-MPC2}: Scalable, robust
  world models for continuous control}}.
\newblock International Conference on Learning Representations,
  \bibinfo{pages}{47376--47405} (\bibinfo{year}{2024}).

\bibitem{xiao2025latentdriver}
\bibinfo{author}{Xiao, L.} \emph{et~al.} \emph{\bibinfo{title}{Learning
  multiple probabilistic decisions from latent world model in autonomous
  driving}}.
\newblock 2025 IEEE International Conference on Robotics and Automation,
  \bibinfo{pages}{1279--1285} (\bibinfo{publisher}{IEEE},
  \bibinfo{year}{2025}).

\bibitem{yang2026autojepa}
\bibinfo{author}{Yang, J.}, \bibinfo{author}{Chen, Z.}, \bibinfo{author}{Huang,
  C.} \& \bibinfo{author}{Li, J.}
\newblock \bibinfo{title}{{Auto-JEPA}: A latent world model of continuous
  intent for end-to-end autonomous driving} (\bibinfo{year}{2026}).
\newblock
  \bibinfo{eprint}{{\href{https://arxiv.org/abs/2607.29031}{{arXiv:2607.29031}}}}.
\par\nopagebreak\textbf{This paper predicts continuous driving intent in a
  future-trajectory latent space and uses it to retrieve and rank executable
  trajectories, linking joint-embedding prediction directly to end-to-end
  planning.}\par

\bibitem{min2024driveworld}
\bibinfo{author}{Min, C.} \emph{et~al.} \emph{\bibinfo{title}{{DriveWorld}:
  {4D} pre-trained scene understanding via world models for autonomous
  driving}}.
\newblock Proceedings of the IEEE/CVF Conference on Computer Vision and Pattern
  Recognition, \bibinfo{pages}{15522--15533} (\bibinfo{year}{2024}).

\bibitem{hu2024drivingworld}
\bibinfo{author}{Hu, X.} \emph{et~al.} \emph{\bibinfo{title}{{DrivingWorld}:
  Constructing world model for autonomous driving via video {GPT}}}.
\newblock Pattern Recognition -- ICPR 2026, \bibinfo{pages}{276--291}
  (\bibinfo{year}{2026}).

\bibitem{yang2025resim}
\bibinfo{author}{Yang, J.} \emph{et~al.} \emph{\bibinfo{title}{{ReSim}:
  Reliable world simulation for autonomous driving}}.
\newblock Advances in Neural Information Processing Systems,
  Vol.~\bibinfo{volume}{38}, \bibinfo{pages}{167710--167741}
  (\bibinfo{year}{2025}).

\bibitem{zhou2025hermes}
\bibinfo{author}{Zhou, X.} \emph{et~al.} \emph{\bibinfo{title}{{HERMES}: A
  unified self-driving world model for simultaneous {3D} scene understanding
  and generation}}.
\newblock Proceedings of the IEEE/CVF International Conference on Computer
  Vision, \bibinfo{pages}{27817--27827} (\bibinfo{year}{2025}).

\bibitem{liang2026lidarcrafter}
\bibinfo{author}{Liang, A.} \emph{et~al.} \emph{\bibinfo{title}{{LiDARCrafter}:
  Dynamic {4D} world modeling from {LiDAR} sequences}}.
\newblock Proceedings of the AAAI Conference on Artificial Intelligence,
  Vol.~\bibinfo{volume}{40}, \bibinfo{pages}{18406--18414}
  (\bibinfo{year}{2026}).

\bibitem{hu2024gump}
\bibinfo{author}{Hu, Y.} \emph{et~al.} \emph{\bibinfo{title}{Solving motion
  planning tasks with a scalable generative model}}.
\newblock Computer Vision -- ECCV 2024, \bibinfo{pages}{386--404}
  (\bibinfo{year}{2024}).

\bibitem{occsim2026}
\bibinfo{author}{Liu, T.}, \bibinfo{author}{Zhao, S.},
  \bibinfo{author}{Pourkeshavarz, M.}, \bibinfo{author}{Li, W.} \&
  \bibinfo{author}{Rhinehart, N.}
\newblock \bibinfo{title}{{OccSim}: Multi-kilometer simulation with
  long-horizon occupancy world models} (\bibinfo{year}{2026}).
\newblock
  \bibinfo{eprint}{{\href{https://arxiv.org/abs/2603.28887}{{arXiv:2603.28887}}}}.

\bibitem{zhu2026dlwm}
\bibinfo{author}{Zhu, Y.} \emph{et~al.} \emph{\bibinfo{title}{{DLWM}: Dual
  latent world models enable holistic {Gaussian}-centric pre-training in
  autonomous driving}}.
\newblock Proceedings of the IEEE/CVF Conference on Computer Vision and Pattern
  Recognition, \bibinfo{pages}{39713--39723} (\bibinfo{year}{2026}).

\bibitem{tian2023occ3d}
\bibinfo{author}{Tian, X.} \emph{et~al.} \emph{\bibinfo{title}{{Occ3D}: A
  large-scale {3D} occupancy prediction benchmark for autonomous driving}}.
\newblock Advances in Neural Information Processing Systems,
  Vol.~\bibinfo{volume}{36}, \bibinfo{pages}{64318--64330}
  (\bibinfo{year}{2023}).

\bibitem{lipman2023flow}
\bibinfo{author}{Lipman, Y.}, \bibinfo{author}{Chen, R. T.~Q.},
  \bibinfo{author}{Ben-Hamu, H.}, \bibinfo{author}{Nickel, M.} \&
  \bibinfo{author}{Le, M.} \emph{\bibinfo{title}{Flow matching for generative
  modeling}}.
\newblock International Conference on Learning Representations
  (\bibinfo{year}{2023}).

\bibitem{zhang2025epona}
\bibinfo{author}{Zhang, K.} \emph{et~al.} \emph{\bibinfo{title}{{Epona}:
  Autoregressive diffusion world model for autonomous driving}}.
\newblock Proceedings of the IEEE/CVF International Conference on Computer
  Vision, \bibinfo{pages}{27220--27230} (\bibinfo{year}{2025}).

\bibitem{song2021ddim}
\bibinfo{author}{Song, J.}, \bibinfo{author}{Meng, C.} \&
  \bibinfo{author}{Ermon, S.} \emph{\bibinfo{title}{Denoising diffusion
  implicit models}}.
\newblock International Conference on Learning Representations
  (\bibinfo{year}{2021}).

\bibitem{lu2026driftworld}
\bibinfo{author}{Lu, S.}, \bibinfo{author}{Chen, H.}, \bibinfo{author}{Ye, W.}
  \& \bibinfo{author}{Du, Y.}
\newblock \bibinfo{title}{{DriftWorld}: Fast world modeling through drifting}
  (\bibinfo{year}{2026}).
\newblock
  \bibinfo{eprint}{{\href{https://arxiv.org/abs/2607.15065}{{arXiv:2607.15065}}}}.

\bibitem{zhang2026horizondrive}
\bibinfo{author}{Zhang, C.} \emph{et~al.}
\newblock \bibinfo{title}{{HorizonDrive}: Self-corrective autoregressive world
  model for long-horizon driving simulation} (\bibinfo{year}{2026}).
\newblock
  \bibinfo{eprint}{{\href{https://arxiv.org/abs/2605.11596}{{arXiv:2605.11596}}}}.

\bibitem{ge2024contentbias}
\bibinfo{author}{Ge, S.}, \bibinfo{author}{Mahapatra, A.},
  \bibinfo{author}{Parmar, G.}, \bibinfo{author}{Zhu, J.-Y.} \&
  \bibinfo{author}{Huang, J.-B.} \emph{\bibinfo{title}{On the content bias in
  {Fréchet Video Distance}}}.
\newblock Proceedings of the IEEE/CVF Conference on Computer Vision and Pattern
  Recognition, \bibinfo{pages}{7277--7288} (\bibinfo{year}{2024}).

\bibitem{guo2025genesis}
\bibinfo{author}{Guo, X.} \emph{et~al.} \emph{\bibinfo{title}{Genesis:
  Multimodal driving scene generation with spatio-temporal and cross-modal
  consistency}}.
\newblock Advances in Neural Information Processing Systems,
  Vol.~\bibinfo{volume}{38}, \bibinfo{pages}{60431--60455}
  (\bibinfo{year}{2025}).

\bibitem{geiger2012kitti}
\bibinfo{author}{Geiger, A.}, \bibinfo{author}{Lenz, P.} \&
  \bibinfo{author}{Urtasun, R.} \emph{\bibinfo{title}{Are we ready for
  autonomous driving? the {KITTI} vision benchmark suite}}.
\newblock Proceedings of the IEEE Conference on Computer Vision and Pattern
  Recognition, \bibinfo{pages}{3354--3361} (\bibinfo{year}{2012}).

\bibitem{liao2021kitti360}
\bibinfo{author}{Liao, Y.}, \bibinfo{author}{Xie, J.} \&
  \bibinfo{author}{Geiger, A.}
\newblock \bibinfo{title}{{KITTI-360}: A novel dataset and benchmarks for urban
  scene understanding in {2D} and {3D}}.
\newblock \emph{\bibinfo{journal}{IEEE Transactions on Pattern Analysis and
  Machine Intelligence}} \textbf{\bibinfo{volume}{45}},
  \bibinfo{pages}{3292--3310} (\bibinfo{year}{2023}).

\bibitem{caesar2020nuscenes}
\bibinfo{author}{Caesar, H.} \emph{et~al.} \emph{\bibinfo{title}{{nuScenes}: A
  multimodal dataset for autonomous driving}}.
\newblock Proceedings of the IEEE/CVF Conference on Computer Vision and Pattern
  Recognition, \bibinfo{pages}{11621--11631} (\bibinfo{year}{2020}).

\bibitem{ettinger2021womd}
\bibinfo{author}{Ettinger, S.} \emph{et~al.} \emph{\bibinfo{title}{Large scale
  interactive motion forecasting for autonomous driving: The {Waymo Open Motion
  Dataset}}}.
\newblock Proceedings of the IEEE/CVF International Conference on Computer
  Vision, \bibinfo{pages}{9710--9719} (\bibinfo{year}{2021}).

\bibitem{wilson2023argoverse2}
\bibinfo{author}{Wilson, B.} \emph{et~al.} \emph{\bibinfo{title}{{Argoverse 2}:
  Next generation datasets for self-driving perception and forecasting}}.
\newblock Proceedings of the Neural Information Processing Systems Track on
  Datasets and Benchmarks, Vol.~\bibinfo{volume}{1} (\bibinfo{year}{2021}).

\bibitem{kesten2020lyft}
\bibinfo{author}{Houston, J.} \emph{et~al.} \emph{\bibinfo{title}{One thousand
  and one hours: Self-driving motion prediction dataset}}.
\newblock Proceedings of the 2020 Conference on Robot Learning, Vol.
  \bibinfo{volume}{155} of \emph{\bibinfo{series}{Proceedings of Machine
  Learning Research}}, \bibinfo{pages}{409--418} (\bibinfo{year}{2021}).

\bibitem{opendrivelab2023openscene}
\bibinfo{author}{{OpenDriveLab}}.
\newblock \bibinfo{title}{{OpenScene}: The largest up-to-date {3D} occupancy
  prediction benchmark in autonomous driving}.
\newblock \bibinfo{howpublished}{GitHub repository} (\bibinfo{year}{2023}).
\newblock \urlprefix\url{https://github.com/OpenDriveLab/OpenScene}.
\newblock \bibinfo{note}{Occupancy and flow annotations built on nuPlan}.

\bibitem{ma2024cam4docc}
\bibinfo{author}{Ma, J.} \emph{et~al.} \emph{\bibinfo{title}{{Cam4DOcc}:
  Benchmark for camera-only {4D} occupancy forecasting in autonomous driving
  applications}}.
\newblock Proceedings of the IEEE/CVF Conference on Computer Vision and Pattern
  Recognition, \bibinfo{pages}{21486--21495} (\bibinfo{year}{2024}).

\bibitem{wang2025uniocc}
\bibinfo{author}{Wang, Y.} \emph{et~al.} \emph{\bibinfo{title}{{UniOcc}: A
  unified benchmark for occupancy forecasting and prediction in autonomous
  driving}}.
\newblock Proceedings of the IEEE/CVF International Conference on Computer
  Vision, \bibinfo{pages}{25560--25570} (\bibinfo{year}{2025}).

\bibitem{qin2024worldsimbench}
\bibinfo{author}{Qin, Y.} \emph{et~al.} \emph{\bibinfo{title}{{WorldSimBench}:
  Towards video generation models as world simulators}}.
\newblock Proceedings of the 42nd International Conference on Machine Learning,
  Vol. \bibinfo{volume}{267} of \emph{\bibinfo{series}{Proceedings of Machine
  Learning Research}}, \bibinfo{pages}{50338--50362} (\bibinfo{year}{2025}).

\bibitem{zhou2026drivinggen}
\bibinfo{author}{Zhou, Y.} \emph{et~al.} \emph{\bibinfo{title}{{DrivingGen}: A
  comprehensive benchmark for generative video world models in autonomous
  driving}}.
\newblock International Conference on Learning Representations
  (\bibinfo{year}{2026}).

\bibitem{liang2025worldlens}
\bibinfo{author}{Liang, A.} \emph{et~al.} \emph{\bibinfo{title}{{WorldLens}:
  Full-spectrum evaluations of driving world models in real world}}.
\newblock Proceedings of the IEEE/CVF Conference on Computer Vision and Pattern
  Recognition, \bibinfo{pages}{36385--36399} (\bibinfo{year}{2026}).

\bibitem{arai2024actbench}
\bibinfo{author}{Arai, H.}, \bibinfo{author}{Ishihara, K.},
  \bibinfo{author}{Takahashi, T.} \& \bibinfo{author}{Yamaguchi, Y.}
  \emph{\bibinfo{title}{{ACT-Bench}: Towards action controllable world models
  for autonomous driving}}.
\newblock International Conference on Learning Representations
  (\bibinfo{year}{2025}).

\bibitem{montali2023wosac}
\bibinfo{author}{Montali, N.} \emph{et~al.} \emph{\bibinfo{title}{The {Waymo
  Open Sim Agents Challenge}}}.
\newblock Advances in Neural Information Processing Systems,
  Vol.~\bibinfo{volume}{36}, \bibinfo{pages}{59151--59171}
  (\bibinfo{year}{2023}).

\bibitem{zhang2026reactsimbench}
\bibinfo{author}{Zhang, Z.} \emph{et~al.}
\newblock \bibinfo{title}{{ReactSim-Bench}: Benchmarking reactive behavior
  world model simulation in autonomous driving} (\bibinfo{year}{2026}).
\newblock
  \bibinfo{eprint}{{\href{https://arxiv.org/abs/2606.14058}{{arXiv:2606.14058}}}}.

\bibitem{dauner2024navsim}
\bibinfo{author}{Dauner, D.} \emph{et~al.} \emph{\bibinfo{title}{{NAVSIM}:
  Data-driven non-reactive autonomous vehicle simulation and benchmarking}}.
\newblock Advances in Neural Information Processing Systems,
  Vol.~\bibinfo{volume}{37}, \bibinfo{pages}{28706--28719}
  (\bibinfo{year}{2024}).

\bibitem{cao2025navsimv2}
\bibinfo{author}{Cao, W.} \emph{et~al.} \emph{\bibinfo{title}{Pseudo-simulation
  for autonomous driving}}.
\newblock Proceedings of the 9th Conference on Robot Learning, Vol.
  \bibinfo{volume}{305} of \emph{\bibinfo{series}{Proceedings of Machine
  Learning Research}}, \bibinfo{pages}{4709--4722} (\bibinfo{year}{2025}).

\bibitem{carlaleaderboard}
\bibinfo{author}{{CARLA Autonomous Driving Leaderboard}}.
\newblock \bibinfo{title}{Evaluation criteria for the {Leaderboard 2.0}}.
\newblock \urlprefix\url{https://leaderboard.carla.org/evaluation_v2_0/}.

\bibitem{jia2024bench2drive}
\bibinfo{author}{Jia, X.}, \bibinfo{author}{Yang, Z.}, \bibinfo{author}{Li,
  Q.}, \bibinfo{author}{Zhang, Z.} \& \bibinfo{author}{Yan, J.}
  \emph{\bibinfo{title}{{Bench2Drive}: Towards multi-ability benchmarking of
  closed-loop end-to-end autonomous driving}}.
\newblock Advances in Neural Information Processing Systems,
  Vol.~\bibinfo{volume}{37}, \bibinfo{pages}{819--844} (\bibinfo{year}{2024}).

\bibitem{karnchanachari2024nuplan}
\bibinfo{author}{Karnchanachari, N.} \emph{et~al.}
  \emph{\bibinfo{title}{Towards learning-based planning: The {nuPlan} benchmark
  for real-world autonomous driving}}.
\newblock IEEE International Conference on Robotics and Automation (ICRA),
  \bibinfo{pages}{629--636} (\bibinfo{year}{2024}).

\bibitem{sun2020waymo}
\bibinfo{author}{Sun, P.} \emph{et~al.} \emph{\bibinfo{title}{Scalability in
  perception for autonomous driving: {Waymo Open Dataset}}}.
\newblock Proceedings of the IEEE/CVF Conference on Computer Vision and Pattern
  Recognition, \bibinfo{pages}{2446--2454} (\bibinfo{year}{2020}).

\bibitem{kim2020videopanoptic}
\bibinfo{author}{Kim, D.}, \bibinfo{author}{Woo, S.}, \bibinfo{author}{Lee,
  J.-Y.} \& \bibinfo{author}{Kweon, I.~S.} \emph{\bibinfo{title}{Video panoptic
  segmentation}}.
\newblock Proceedings of the IEEE/CVF Conference on Computer Vision and Pattern
  Recognition, \bibinfo{pages}{9856--9865} (\bibinfo{year}{2020}).

\bibitem{li2025simworld}
\bibinfo{author}{Li, X.} \emph{et~al.} \emph{\bibinfo{title}{{SimWorld}: A
  unified benchmark for simulator-conditioned scene generation via world
  model}}.
\newblock IEEE/RSJ International Conference on Intelligent Robots and Systems
  (IROS), \bibinfo{pages}{927--934} (\bibinfo{year}{2025}).

\bibitem{wang2025drivegen}
\bibinfo{author}{Wang, J.} \emph{et~al.} \emph{\bibinfo{title}{{Drive\&Gen}:
  Co-evaluating end-to-end driving and video generation models}}.
\newblock IEEE/RSJ International Conference on Intelligent Robots and Systems
  (IROS), \bibinfo{pages}{8934--8941} (\bibinfo{year}{2025}).

\bibitem{li2025wote}
\bibinfo{author}{Li, Y.} \emph{et~al.} \emph{\bibinfo{title}{End-to-end driving
  with online trajectory evaluation via {BEV} world model}}.
\newblock Proceedings of the IEEE/CVF International Conference on Computer
  Vision, \bibinfo{pages}{27137--27146} (\bibinfo{year}{2025}).

\bibitem{yang2026autorsi}
\bibinfo{author}{Yang, J.}, \bibinfo{author}{Chen, Z.}, \bibinfo{author}{Xiao,
  P.}, \bibinfo{author}{Huang, C.} \& \bibinfo{author}{Li, J.}
\newblock \bibinfo{title}{{AutoRSI}: Recursive self-improvement for end-to-end
  autonomous driving} (\bibinfo{year}{2026}).
\newblock
  \bibinfo{eprint}{{\href{https://arxiv.org/abs/2612.34776}{{arXiv:2612.34776}}}}.

\bibitem{ang2026adaptivewam}
\bibinfo{author}{Ang, S.}, \bibinfo{author}{Yang, Y.} \& \bibinfo{author}{Wang,
  Y.}
\newblock \bibinfo{title}{{Adaptive-WAM}: Quality-guided early-exit planning
  from intermediate video-diffusion features} (\bibinfo{year}{2026}).
\newblock
  \bibinfo{eprint}{{\href{https://arxiv.org/abs/2608.06008}{{arXiv:2608.06008}}}}.

\bibitem{oefinger2026admissibility}
\bibinfo{author}{Oefinger, C.}, \bibinfo{author}{Schäfer, F.~R.},
  \bibinfo{author}{Moller, K.}, \bibinfo{author}{Piccinini, M.} \&
  \bibinfo{author}{Betz, J.}
\newblock \bibinfo{title}{Validate the dream before you trust its verdict:
  Admissibility for world-model simulators} (\bibinfo{year}{2026}).
\newblock
  \bibinfo{eprint}{{\href{https://arxiv.org/abs/2607.07196}{{arXiv:2607.07196}}}}.

\bibitem{liu2024rarity}
\bibinfo{author}{Liu, H.~X.} \& \bibinfo{author}{Feng, S.}
\newblock \bibinfo{title}{Curse of rarity for autonomous vehicles}.
\newblock \emph{\bibinfo{journal}{Nature Communications}}
  \textbf{\bibinfo{volume}{15}}, \bibinfo{pages}{4808} (\bibinfo{year}{2024}).

\bibitem{srinivasan2021merging}
\bibinfo{author}{Srinivasan, A.~R.} \emph{et~al.}
  \emph{\bibinfo{title}{Comparing merging behaviors observed in naturalistic
  data with behaviors generated by a machine learned model}}.
\newblock 2021 IEEE International Intelligent Transportation Systems Conference
  (ITSC), \bibinfo{pages}{3787--3792} (\bibinfo{year}{2021}).

\bibitem{zhao2017accelerated}
\bibinfo{author}{Zhao, D.} \emph{et~al.}
\newblock \bibinfo{title}{Accelerated evaluation of automated vehicles safety
  in lane-change scenarios based on importance sampling techniques}.
\newblock \emph{\bibinfo{journal}{IEEE Transactions on Intelligent
  Transportation Systems}} \textbf{\bibinfo{volume}{18}},
  \bibinfo{pages}{595--607} (\bibinfo{year}{2017}).

\bibitem{feng2021intelligent}
\bibinfo{author}{Feng, S.}, \bibinfo{author}{Yan, X.}, \bibinfo{author}{Sun,
  H.}, \bibinfo{author}{Feng, Y.} \& \bibinfo{author}{Liu, H.~X.}
\newblock \bibinfo{title}{Intelligent driving intelligence test for autonomous
  vehicles with naturalistic and adversarial environment}.
\newblock \emph{\bibinfo{journal}{Nature Communications}}
  \textbf{\bibinfo{volume}{12}}, \bibinfo{pages}{748} (\bibinfo{year}{2021}).

\bibitem{assran2023ijepa}
\bibinfo{author}{Assran, M.} \emph{et~al.}
  \emph{\bibinfo{title}{Self-supervised learning from images with a
  joint-embedding predictive architecture}}.
\newblock Proceedings of the IEEE/CVF Conference on Computer Vision and Pattern
  Recognition, \bibinfo{pages}{15619--15629} (\bibinfo{year}{2023}).

\bibitem{assran2025vjepa2}
\bibinfo{author}{Assran, M.} \emph{et~al.}
\newblock \bibinfo{title}{{V-JEPA 2}: Self-supervised video models enable
  understanding, prediction and planning} (\bibinfo{year}{2025}).
\newblock
  \bibinfo{eprint}{{\href{https://arxiv.org/abs/2506.09985}{{arXiv:2506.09985}}}}.

\bibitem{jiang2026waymo}
\bibinfo{author}{Jiang, C.~M.}, \bibinfo{author}{Masotto, X.} \&
  \bibinfo{author}{Sun, B.}
\newblock \bibinfo{title}{The {Waymo} world model: A new frontier for
  autonomous driving simulation}.
\newblock \bibinfo{howpublished}{Waypoint, the official Waymo blog, 6 February}
  (\bibinfo{year}{2026}).
\newblock
  \urlprefix\url{https://waymo.com/blog/2026/02/the-waymo-world-model-a-new-frontier-for-autonomous-driving-simulation/}.

\bibitem{fisac2019hierarchical}
\bibinfo{author}{Fisac, J.~F.} \emph{et~al.} \emph{\bibinfo{title}{Hierarchical
  game-theoretic planning for autonomous vehicles}}.
\newblock 2019 International Conference on Robotics and Automation (ICRA),
  \bibinfo{pages}{9590--9596} (\bibinfo{year}{2019}).

\bibitem{lecun2026revolution}
\bibinfo{author}{LeCun, Y.} \& \bibinfo{author}{Fung, P.}
\newblock \bibinfo{title}{World models: Enabling the next {AI} revolution}.
\newblock \emph{\bibinfo{journal}{AI Magazine}} \textbf{\bibinfo{volume}{47}},
  \bibinfo{pages}{e70110} (\bibinfo{year}{2026}).

\bibitem{zhang2026hjepa}
\bibinfo{author}{Zhang, W.}, \bibinfo{author}{Terver, B.},
  \bibinfo{author}{Rabbat, M.}, \bibinfo{author}{LeCun, Y.} \&
  \bibinfo{author}{Balestriero, R.}
\newblock \bibinfo{title}{{H-JEPA}: End-to-end learning of hierarchical world
  models for visual planning} (\bibinfo{year}{2026}).
\newblock
  \bibinfo{eprint}{{\href{https://arxiv.org/abs/2610.06805}{{arXiv:2610.06805}}}}.

\bibitem{peng2026energyefficient}
\bibinfo{author}{Peng, Z.} \& \bibinfo{author}{Fan, Z.}
\newblock \bibinfo{title}{Energy-efficient control for electric vehicles
  incorporating environment-aware reinforcement learning}.
\newblock \emph{\bibinfo{journal}{Transactions of China Electrotechnical
  Society}} \textbf{\bibinfo{volume}{41}}, \bibinfo{pages}{5712--5728}
  (\bibinfo{year}{2026}).

\bibitem{lee2020ecodriving}
\bibinfo{author}{Lee, H.}, \bibinfo{author}{Kim, N.} \& \bibinfo{author}{Cha,
  S.~W.}
\newblock \bibinfo{title}{Model-based reinforcement learning for eco-driving
  control of electric vehicles}.
\newblock \emph{\bibinfo{journal}{IEEE Access}} \textbf{\bibinfo{volume}{8}},
  \bibinfo{pages}{202886--202896} (\bibinfo{year}{2020}).

\bibitem{dong2021enhanced}
\bibinfo{author}{Dong, H.}, \bibinfo{author}{Zhuang, W.},
  \bibinfo{author}{Chen, B.}, \bibinfo{author}{Yin, G.} \&
  \bibinfo{author}{Wang, Y.}
\newblock \bibinfo{title}{Enhanced eco-approach control of connected electric
  vehicles at signalized intersection with queue discharge prediction}.
\newblock \emph{\bibinfo{journal}{IEEE Transactions on Vehicular Technology}}
  \textbf{\bibinfo{volume}{70}}, \bibinfo{pages}{5457--5469}
  (\bibinfo{year}{2021}).

\bibitem{stern2018dissipation}
\bibinfo{author}{Stern, R.~E.} \emph{et~al.}
\newblock \bibinfo{title}{Dissipation of stop-and-go waves via control of
  autonomous vehicles: Field experiments}.
\newblock \emph{\bibinfo{journal}{Transportation Research Part C: Emerging
  Technologies}} \textbf{\bibinfo{volume}{89}}, \bibinfo{pages}{205--221}
  (\bibinfo{year}{2018}).

\bibitem{jayawardana2025mitigating}
\bibinfo{author}{Jayawardana, V.} \emph{et~al.}
\newblock \bibinfo{title}{Mitigating metropolitan carbon emissions with dynamic
  eco-driving at scale}.
\newblock \emph{\bibinfo{journal}{Transportation Research Part C: Emerging
  Technologies}} \textbf{\bibinfo{volume}{179}}, \bibinfo{pages}{105146}
  (\bibinfo{year}{2025}).

\bibitem{feng2026stagnation}
\bibinfo{author}{Feng, S.} \emph{et~al.}
\newblock \bibinfo{title}{Breaking through safety performance stagnation in
  autonomous vehicles with dense learning}.
\newblock \emph{\bibinfo{journal}{Nature Communications}}
  \textbf{\bibinfo{volume}{17}}, \bibinfo{pages}{3163} (\bibinfo{year}{2026}).

\bibitem{li2026worldengine}
\bibinfo{author}{Li, T.} \emph{et~al.}
\newblock \bibinfo{title}{{World Engine}: Towards the era of post-training for
  autonomous driving} (\bibinfo{year}{2026}).
\newblock
  \bibinfo{eprint}{{\href{https://arxiv.org/abs/2606.19836}{{arXiv:2606.19836}}}}.

\bibitem{silver2025experience}
\bibinfo{author}{Silver, D.} \& \bibinfo{author}{Sutton, R.~S.}
\newblock \bibinfo{title}{Welcome to the era of experience}.
\newblock \bibinfo{howpublished}{Preprint} (\bibinfo{year}{2025}).
\newblock
  \urlprefix\url{https://storage.googleapis.com/deepmind-media/Era-of-Experience%20/The%20Era%20of%20Experience%20Paper.pdf}.

\bibitem{tang2022interventional}
\bibinfo{author}{Tang, C.}, \bibinfo{author}{Zhan, W.} \&
  \bibinfo{author}{Tomizuka, M.} \emph{\bibinfo{title}{Interventional behavior
  prediction: Avoiding overly confident anticipation in interactive
  prediction}}.
\newblock 2022 IEEE/RSJ International Conference on Intelligent Robots and
  Systems (IROS), \bibinfo{pages}{11409--11415} (\bibinfo{year}{2022}).

\end{thebibliography}
\endgroup

\end{document}